\documentclass[journal]{IEEEtran}

\usepackage{cite}
\usepackage{graphicx}
\usepackage{amsmath,amssymb}
\usepackage{amsthm}
\usepackage{booktabs}
\usepackage{comment}
\usepackage{algorithm}
\usepackage{algorithmic}
\usepackage{url}
\usepackage{xcolor}
\usepackage[caption=false,font=footnotesize]{subfig}
\usepackage{hyperref}

\theoremstyle{definition}

\newtheorem{theorem}{Theorem}

\begin{document}

\title{A Knowledge-Base-Grounded Framework for Task-Agnostic Semantic Communication via In-Context LLM Decoding}

\author{Shumin~Yao,
        Aini~Li,
        Jiaqiong~Zhou,
        Hao~Chen,
        Yaping~Sun,
        Nan~Ma,
        and~Xiaodong~Xu%
\thanks{S. Yao, A. Li, J. Zhou, H. Chen\textit{ (corresponding author)}, and Y. Sun\textit{ (corresponding author)} are with the Department of Broadband Communication, Pengcheng Laboratory, Shenzhen 518066, China (e-mails: aini.li@hotmail.com; yaoshm@pcl.ac.cn; chenh03@pcl.ac.cn).}%
\thanks{N. Ma and X. Xu are with the State Key Laboratory of Networking and Switching Technology, Beijing University of Posts and Telecommunications, Beijing 100876, China, and also with the Department of Broadband Communication, Pengcheng Laboratory, Shenzhen 518066, China (emails: manan@bupt.edu.cn; xuxiaodong@bupt.edu.cn)}%
}

\maketitle

\begin{abstract}
Existing semantic communication systems are powerful but limited by their task-specific design, requiring costly retraining for new applications and lacking the ability to interpret high-level instructions. The advent of large language models (LLMs) offers a path toward task-agnostic communication, yet these models cannot natively comprehend non-textual source messages or physical channel conditions. Existing approaches bridge this gap with costly task-specific fine-tuning or auxiliary modules, which compromises the goal of a universal system. This paper introduces the first framework that enables a frozen, off-the-shelf LLM to act as the core reasoning engine for semantic communication, eliminating the need for any model retraining. Our key innovation is a knowledge-base-grounded tokenization process that translates raw perceptual messages and channel state information directly into the LLM's native vocabulary. This translation allows the LLM to reason about the source content, transmission conditions, and on-the-fly task requirements within a single, unified prompt. This grounds the model's abstract textual knowledge in the physical world. Extensive experiments show that the proposed approach generalizes across downstream tasks, remains interpretable, and is robust to channel conditions.
\end{abstract}


\section{Introduction}
Semantic communication is emerging as a new approach that shifts the goal of information transmission from bit-level accuracy to the conveyance of meaning~\cite{gunduz2022beyond}. By focusing on what is semantically relevant, this approach promises gains in communication efficiency \cite{luo2022semantic}. Powered by advances in artificial intelligence, semantic communication provides a foundation for reliable and intelligent message exchange among smart devices. This has given rise to the field of task-oriented semantic communication, where the objective is to support collaborative intelligent applications.

However, the evolution of task-oriented semantic communication has been constrained by a persistent obstacle: existing frameworks are overwhelmingly task-specific. A system designed for one application, such as image classification~\cite{yang2021semantic}, speech recognition~\cite{weng2021semantic}, or visual question answering~\cite{xie2021task}, must be retrained or extensively fine-tuned to support new ones. This limitation arises because their architectures, from encoder to decoder, are optimized end-to-end for a single, predefined objective, causing the learned semantic representations to become highly specialized. Separate from this architectural rigidity, these systems also lack a key capability: task interpretation. They are not designed to comprehend high-level instructions provided at runtime, such as a user's intent expressed in natural language. This lack of both architectural flexibility and interpretive power severely limits their scalability and adaptability in real-world environments.

The advent of large language models (LLMs) offers a path toward task-agnostic communication. With their powerful in-context learning capabilities~\cite{min2022rethinking}, LLMs are well suited to act as the core reasoning engine at the receiver, capable of interpreting and executing tasks specified in natural language. However, integrating these powerful models into a communication system is not straightforward. The core challenge is that LLMs, pre-trained on vast text corpora, lack an innate understanding of non-textual data. They cannot directly interpret the perceptual content of source data, such as the objects and relationships within an image. More critically for wireless communication, they are completely unaware of the physical transmission channel, including its noise and fading conditions. Thus, existing approaches adopt costly task-specific fine-tuning or the integration of separate modality-bridging modules \cite{alayrac2022flamingo}\cite{li2023blip}\cite{liu2023visual}, compromising the goal of creating a task-agnostic system.

In this work, we introduce the first, to our knowledge, task-agnostic semantic communication framework built upon a \textit{frozen off-the-shelf} LLM. Via a knowledge-driven methodology, we allow the LLM to reason about the source content, transmission conditions, and on-the-fly task requirements, all within a single, unified prompt, a capability not achievable by prior methods. The main contributions of our work are summarized as follows:
\begin{itemize}
    \item We propose an end-to-end, knowledge-base-grounded, task-agnostic semantic communication framework that uses an LLM as its central reasoning engine. At the heart of our framework is a knowledge-base-grounded tokenization mechanism that translates raw perceptual messages (e.g., images) and channel state information into the LLM's native token space. With this tokenization, we enable the LLM to natively process and reason over the outcomes of semantic communication tasks, all without requiring costly task-specific fine-tuning or the integration of separate modality-bridging modules. 
    \item We propose a knowledge base construction approach to enable the aforementioned tokenization. This approach links the LLM's vocabulary to a rich set of pre-trained semantic vectors corresponding to perceptual concepts. With this approach, we construct static and pre-computed source and channel knowledge bases. They serve as a bridge between the abstract world of text and the physical world of perception, empowering the LLM to reason about the source message and channel conditions as if it had senses of its own. 
    \item We conduct experiments across multiple semantic tasks and channel settings to validate the framework's feasibility. The results demonstrate that the unified knowledge base can support task-aware semantic inference without task-specific model retraining, confirming the practicality of the proposed design.
\end{itemize}


\section{Related Work}
The integration of language models into semantic communication has evolved from using specialized models for narrow tasks to using LLMs as more versatile components. However, prior work has yet to achieve a task-agnostic system centered on a unified reasoning engine. We categorize the landscape into two major threads: systems relying on specialized or fine-tuned models, and those that use LLMs as limited, component-level enhancements.

\subsection{Specialized Models for Task-Specific Semantic Communication}

An early line of research focused on adapting transformer-based language models for robust textual communication. Architectures based on bidirectional and auto-regressive Transformers, often short for BART, for instance, have been employed as end-to-end semantic transceivers \cite{chang2024gensc, wei2024language, wang2024uses}. These models excel at reconstructing text from noisy or incomplete transmissions by using bidirectional context and generative restoration. Similarly, models like  bidirectional encoder representations from Transformers, often known as BERT, have been used as dedicated semantic error correction modules at the receiver, predicting and filling in corrupted data frames based on learned contextual dependencies \cite{guo2025semantic, salehi2025llm}.

While effective for their designated tasks, these approaches are task-specific and data-specific. They rely on models that are either trained from scratch or heavily fine-tuned for a single purpose, such as text reconstruction or error correction. They do not possess the broad world knowledge or zero-shot reasoning capabilities of modern LLMs and cannot be easily repurposed for new tasks or modalities without costly retraining.

\subsection{LLMs as Component-Level Enhancements}

With the advent of powerful, pre-trained LLMs, recent work has shifted towards integrating them into semantic communication pipelines. However, these approaches typically treat the LLM as a specialized component or an external tool rather than the central reasoning engine.

\subsubsection{LLMs as Semantic Encoders and Decoders}

A prominent trend is to use LLMs as powerful encoders to transform source data into a transmissible format. For multimodal sources, pretrained vision-language models like Flamingo and GPT-4V are used to convert images or audio into textual descriptions for low-bandwidth transmission \cite{ren2025generative, jiang2025visual, cao2024multimodal, jiang2024large}. To improve fidelity, some methods supplement text with visual prompts \cite{du2024generative} or employ dedicated fusion modules to merge multimodal features before transmission \cite{zhao2024lamosc, ribouh2025large, jiang2025m4sc}. Other works use LLMs to process unstructured text into structured semantic triples or entities, which are more compact and machine-interpretable \cite{chen2025llm, salehi2025llm}. At the receiver end, LLMs like GPT-4o have been used to reconstruct meaning from incomplete data by integrating it with structured knowledge like scene graphs \cite{xiang2025scene}. Another line of work focuses on the LLM's native token space, using its predictive capabilities for joint compression and error correction at the decoder \cite{qiao2025token, wang2025large}.

These studies demonstrate the power of LLMs in creating compact, robust, and meaningful representations. However, they treat the LLM as a powerful but siloed feature extractor, translator, or corrector. They necessitate modality-specific adapters (e.g., visual-to-text fusion modules) or rely on a predefined intermediate representation (e.g., semantic triples), and do not allow the LLM to reason jointly over the source content, channel conditions, and high-level task instructions in a unified manner.

\subsubsection{LLMs as Auxiliary Tools}

A parallel thread of research uses LLMs as external knowledge sources or ``agents" to assist a conventional semantic communication system. For instance, LLMs are used to generate semantic importance maps that guide resource allocation at the encoder \cite{guo2025semantic, zhang2025multimodal, jiang2024semantic}. They can also function as a gating mechanism in mixture-of-experts architectures \cite{liu2025context} or use chain-of-thought reasoning to decompose complex tasks for other modules \cite{yang2025rethinking, xie2024toward}. Generative models like ChatGPT are also widely used to augment training datasets, thereby improving the performance of the main encoding/decoding models \cite{zhao2024enhancing, hu2025task, ni2025interplay}. Knowledge distillation from large ``teacher" LLMs to smaller ``student" transceivers is another common technique \cite{liu2025lightweight}. LLMs like GPT-4 and DeepSeek can also assist semantic encoding by enhancing channel coding robustness through synonym expansion and contextual prompt generation \cite{nam2024language}, as well as by constructing task-specific semantic knowledge bases via corpus collection, entity extraction, and relation analysis \cite{guo2025large}.

While these auxiliary uses are useful, they keep the LLM at arm's length from the core communication process. The LLM provides guidance or data but is not the central engine performing the end-to-end semantic task. This architecture does not use the LLM's full reasoning capacity.

\subsection{Positioning Our Work}

The existing literature, from specialized BART/BERT models to LLMs used as components or auxiliary tools, has progressively advanced the field. However, these methods are limited by the need for task-specific fine-tuning, reliance on modality-bridging adapter modules, or an inability to use the LLM as the core end-to-end reasoning engine. They compromise the goal of a universal and task-agnostic communication system.

This paper introduces the first framework that overcomes these limitations. By developing a knowledge-base-grounded tokenization process, we enable a frozen, off-the-shelf LLM to act as the central reasoning engine. Our method directly translates raw perceptual messages and physical channel state information into the LLM's native vocabulary. This allows the LLM to reason about the source content, transmission conditions, and on-the-fly task requirements within a single prompt, eliminating the need for any model retraining, fine-tuning, or auxiliary modules. Our work thus grounds the LLM's abstract knowledge in the physical world, realizing a new paradigm for universal semantic communication.

\section{Proposed Framework} \label{sec:framework}

\begin{figure*}[t]  
    \centering
    \includegraphics[width=0.7\linewidth]{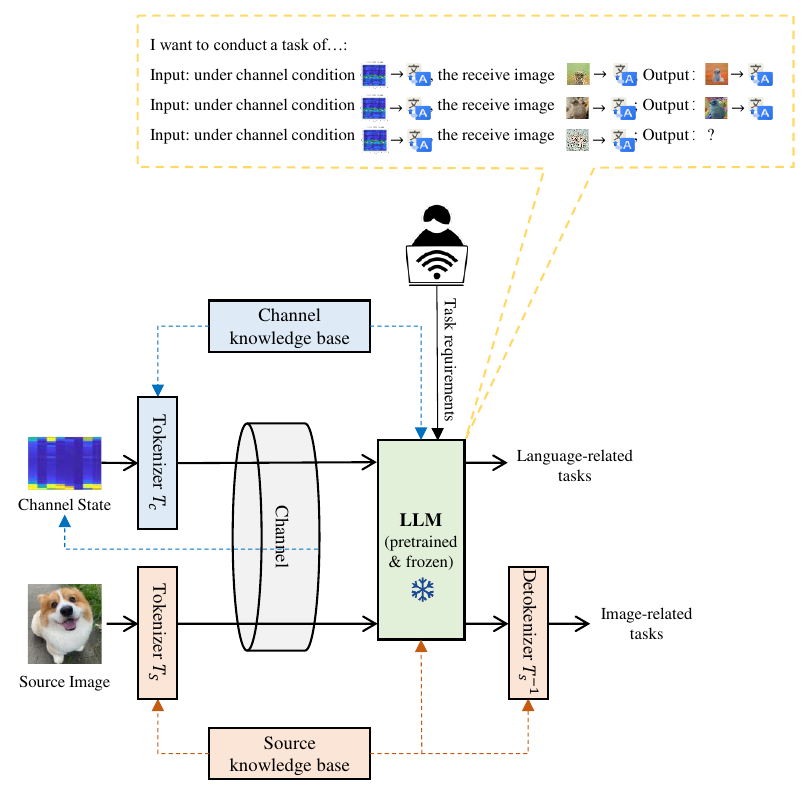}
    \caption{Proposed framework.}
    \label{fig:Framework}
\end{figure*}

The primary objective of this work is to develop an end-to-end semantic communication system capable of performing diverse downstream tasks specified by natural language instructions at the receiver. To accomplish this goal, we propose a novel framework, illustrated in Figure \ref{fig:Framework}, which uses a large language model (LLM) at the receiver as a central reasoning engine. Instead of retraining or fine-tuning the LLM, we design a set of knowledge-driven modules that map the semantics of source messages and channel conditions into the LLM's native token space.

The framework settings are as follows. The transmitter is
equipped with a source tokenizer $T_s(\cdot)$ and a channel
tokenizer $T_c(\cdot)$. The receiver, in addition to containing
a pretrained and frozen LLM, incorporates a source
detokenizer $T_s^{-1}(\cdot)$. Both the transmitter and the
receiver share access to pretrained knowledge bases (KBs),
including a source KB $\mathcal{K}_{s}$ and a channel KB $\mathcal{K}_{c}$.

To support in-context learning without
incurring prohibitive online overhead, the transmitter and
receiver pre-share a set of $P$ clean pilot token sequences,
$\{\mathbf{t}_{\text{pilot}}^{(p)}\}_{p=1}^{P}$, which are generated offline
from a predefined set of pilot messages
$\{\mathbf{x}_{\text{pilot}}^{(p)}\}_{p=1}^{P}$ through the source tokenizer:

\begin{equation}
    \{\mathbf{t}_{\text{pilot}}^{(p)}\}_{p=1}^{P} = T_{s}(\{\mathbf{x}_{\text{pilot}}^{(p)}\}_{p=1}^{P}, \mathcal{K}_{s}).
\end{equation} 

Here, each token within each pilot token sequence
$\mathbf{t}_{\text{pilot}}^{(p)}$
 corresponds to an identifier from the LLM's vocabulary space $\mathcal{V}$, selected from $\mathcal{K}_{s}$ to represent a specific semantic feature of the pilot messages. Because these clean reference tokens and their corresponding downstream task labels are pre-stored at the receiver, they incur zero online transmission overhead.

As shown in Algorithm~\ref{alg:framework}, the communication process begins at the transmitter, which maps a source message (e.g., an image), denoted by $\mathbf{x}$, into a sequence of discrete semantic tokens. For notational convenience, the source message is represented as $\mathbf{x} \in \mathbb{R}^{D_s}$, where $D_s$ denotes the dimensionality of the source representation. The source tokenizer $T_s(\cdot)$ transforms $\mathbf{x}$ into a sequence of semantic tokens $\mathbf{t}_s \in \mathcal{V}^{N_s}$, where $N_s$ denotes the source token-sequence length:
\begin{equation}
\mathbf{t}_s = T_s(\mathbf{x}, \mathcal{K}_s),
\label{eq:source_tokenization}
\end{equation}
with the assistance of the source KB $\mathcal{K}_s$. 
Each token in $\mathbf{t}_s$ is  selected from $\mathcal{K}_{s}$ and corresponds to an identifier from the LLM's vocabulary to represent a specific semantic feature of the source.

In parallel, the transmitter performs channel estimation to obtain the channel state information (CSI), denoted by $\mathbf{h} \in \mathbb{C}^{D_c}$, where $D_c$ denotes the dimensionality of the channel-state representation. The CSI is then tokenized by $T_c(\cdot)$ into a sequence of abstract channel tokens $\mathbf{t}_c \in \mathcal{V}^{N_c}$:
\begin{equation}
    \mathbf{t}_c = T_{c}(\mathbf{h}, \mathcal{K}_{c}),
    \label{eq:channel_tokenizer}
\end{equation} 
with the assistance provided by $\mathcal{K}_{c}$.

Then, the resulting token sequences, $\mathbf{t}_s$ and $\mathbf{t}_c$, are transmitted to the receiver. Rather than transmitting the reference pilots for every source message, the transmitter periodically sends the pilot messages $\{\mathbf{t}_{\text{pilot}}^{(p)}\}_{p=1}^{P}$ over the air according to the channel coherence time, 
thereby restricting the pilot overhead to a negligible fraction
of the coherence block while preserving overall spectral
efficiency.

At the receiver, potentially corrupted versions of the transmitted tokens, denoted as $\hat{\mathbf{t}}_c$, $\hat{\mathbf{t}}_s$, and the periodic corrupted pilots $\{\hat{\mathbf{t}}_{\text{pilot}}^{(p)}\}_{p=1}^{P}$, are obtained. The receiver's primary function is to construct a comprehensive prompt, $\mathbf{p}$, for the LLM. This prompt comprises four key components: the user's task instruction $\mathbf{t}_{r}$, the received channel tokens $\hat{\mathbf{t}}_c$, the received target source tokens $\hat{\mathbf{t}}_s$, and a demonstration block pairing the corrupted online pilots with their corresponding offline clean pilots, denoted as $\{ (\hat{\mathbf{t}}_{\text{pilot}}^{(p)}, \mathbf{t}_{\text{pilot}}^{(p)}) \}_{p=1}^{P}$. This process is formulated as:

\begin{equation}
    \label{eq:prompt}
    \mathbf{p} = \left[\mathbf{t}_r; \hat{\mathbf{t}}_c; \hat{\mathbf{t}}_s; \{ (\hat{\mathbf{t}}_{\text{pilot}}^{(p)}, \mathbf{t}_{\text{pilot}}^{(p)}) \}_{p=1}^{P} \right].
\end{equation}

Since all components are represented as tokens drawn from the same vocabulary, the prompt provides the LLM with a unified context that specifies the task to be performed ($\mathbf{t}_r$), characterizes the channel conditions during transmission ($\hat{\mathbf{t}}_c$), conveys the semantic content of the target source ($\hat{\mathbf{t}}_s$), and demonstrates the current error distribution ($\{ (\hat{\mathbf{t}}_{\text{pilot}}^{(p)}, \mathbf{t}_{\text{pilot}}^{(p)}) \}_{p=1}^{P}$).

To execute the downstream tasks, the receiver inputs the
prompt into the frozen LLM, which then performs in-context
reasoning to generate an output token sequence:
\begin{equation}
    \mathbf{t}_{\mathrm{out}}
    =
    \operatorname{LLM}(\mathbf{p}).
    \label{eq:llm_out}
\end{equation}

From a communication-theoretic perspective, the received
channel tokens $\hat{\mathbf{t}}_c$ provide observable side
information about the channel-dependent corruption of the
received source tokens $\hat{\mathbf{t}}_s$. Accordingly, the
LLM-based recovery process can be interpreted as approximately
seeking the most probable semantic output conditioned on the
task instruction, the corrupted source tokens, and the received
channel tokens:
\begin{equation}
\mathbf{t}_{\mathrm{out}}^{*}
=
\arg\max_{\mathbf{t}_{\mathrm{out}}}
P\!\left(
\mathbf{t}_{\mathrm{out}}
\mid
\hat{\mathbf{t}}_s,
\hat{\mathbf{t}}_c,
\mathbf{t}_r
\right).
\label{eq:map_posterior}
\end{equation}

Under the conditional-independence approximations detailed in
Appendix~B, the posterior maximization in
\eqref{eq:map_posterior} can be approximated as
\begin{equation}
\mathbf{t}_{\mathrm{out}}^{*}
\approx
\arg\max_{\mathbf{t}_{\mathrm{out}}}
\left[
P_{\mathrm{seq}}\!\left(
\hat{\mathbf{t}}_s
\mid
\mathbf{t}_{\mathrm{out}},
\hat{\mathbf{t}}_c
\right)
P\!\left(
\mathbf{t}_{\mathrm{out}}
\mid
\mathbf{t}_r
\right)
\right].
\label{eq:map_decomposition}
\end{equation}

Here, the first term characterizes the CSI-conditioned
likelihood of observing the corrupted source-token sequence
for a candidate semantic output, whereas the second term
represents the task-conditioned semantic prior. The in-context
demonstrations contained in the unified prompt further provide
examples of channel-dependent corrupted-to-clean mappings.
Thus, the channel tokens help constrain the likely
channel-induced token error patterns, while the task instruction
and the prompt demonstrations provide semantic guidance for
recovering the output tokens. The complete channel perturbation
model, conditional-independence assumptions, and probabilistic
derivation are provided in Appendix~B.

The interpretation of the output is task-dependent.
\begin{itemize}
    \item For language-oriented tasks, such as image captioning
    or visual question answering, $\mathbf{t}_{\mathrm{out}}$
    is the final textual result.

    \item For image-related tasks, such as image restoration,
    $\mathbf{t}_{\mathrm{out}}$ represents a sequence of semantic
    tokens corresponding to the target image. This sequence is
    subsequently fed into the source detokenizer
    $T_s^{-1}(\cdot)$ with the aid of $\mathcal{K}_s$:
\end{itemize}
\begin{equation}
    \mathbf{x}'
    =
    T_s^{-1}
    \left(
    \mathbf{t}_{\mathrm{out}},
    \mathcal{K}_s
    \right).
    \label{eq:source_detoken}
\end{equation}

\begin{algorithm}[!ht]
\footnotesize
\caption{End-to-End Task-Agnostic Semantic Communication Process}
\label{alg:framework}
\begin{algorithmic}[1]
    \REQUIRE Source message $\mathbf{x}$, CSI $\mathbf{h}$, task instruction $\mathbf{t}_r$, offline pilot set $\{\mathbf{x}_{\text{pilot}}^{(p)}\}_{p=1}^{P}$, knowledge bases $\mathcal{K}_s, \mathcal{K}_c$.
    \ENSURE Task output sequence $\mathbf{t}_{\text{out}}$ (and restored message $\mathbf{x}'$ if applicable).
    
    \STATE \textit{// Offline Initialization:}
    \STATE Generate pre-shared clean pilot tokens: $\{\mathbf{t}_{\text{pilot}}^{(p)}\}_{p=1}^{P} \leftarrow T_{s}(\{\mathbf{x}_{\text{pilot}}^{(p)}\}_{p=1}^{P}, \mathcal{K}_{s})$;
    
    \STATE \textit{// Transmitter Processing:}
    \STATE Tokenize source message: $\mathbf{t}_s \leftarrow T_{s}(\mathbf{x}, \mathcal{K}_{s})$;
    \STATE Tokenize channel state: $\mathbf{t}_c \leftarrow T_{c}(\mathbf{h}, \mathcal{K}_{c})$;
    \STATE Transmit target tokens $\mathbf{t}_s, \mathbf{t}_c$ and periodic pilot messages over the wireless channel;
    
    \STATE \textit{// Receiver Processing:}
    \STATE Detect corrupted tokens: $\hat{\mathbf{t}}_s$, $\hat{\mathbf{t}}_c$, and $\{\hat{\mathbf{t}}_{\text{pilot}}^{(p)}\}_{p=1}^{P}$;
    \STATE Construct unified prompt: 
    $\mathbf{p} \leftarrow \left[\mathbf{t}_r; \hat{\mathbf{t}}_c; \hat{\mathbf{t}}_s; \{ (\hat{\mathbf{t}}_{\text{pilot}}^{(p)}, \mathbf{t}_{\text{pilot}}^{(p)}) \}_{p=1}^{P} \right]$;
    \STATE Execute LLM in-context reasoning: $\mathbf{t}_{\text{out}} \leftarrow \text{LLM}(\mathbf{p})$;
    
    \IF{task is image-related}
        \STATE Reconstruct physical signal: $\mathbf{x}' \leftarrow T_{s}^{-1}(\mathbf{t}_{\text{out}}, \mathcal{K}_{s})$;
        \RETURN $\mathbf{x}'$;
    \ELSE
        \RETURN $\mathbf{t}_{\text{out}}$;
    \ENDIF
\end{algorithmic}
\end{algorithm}

\section{Knowledge-Driven Tokenization}

In our framework, the tokenizers $T_{s}$ and $T_{c}$ translate non-linguistic data, specifically source content and CSI, into sequences of discrete tokens drawn from the LLM's native vocabulary. This approach enables the representation of diverse data modalities in a ``language" that the LLM can directly interpret and reason about.

We propose a unified, knowledge-driven tokenization method applicable to both the source message and the CSI. The input data are denoted as $\mathbf{u}_i$, where $\mathbf{u}_s$ represents the source message $\mathbf{x}$, and $\mathbf{u}_c$ represents the CSI $\mathbf{h}$. The tokenization process can be generally expressed as:
\begin{equation}
    \mathbf{t}_{i} =T_{i}(\mathbf{u}_i, \mathcal{K}_{i}), \quad i \in \{s, c\}.
\end{equation}

Below, we first illustrate the tokenization process, $T_{i}(\cdot)$, and then  describe the construction of the underlying knowledge base $\mathcal{K}_{i}$.


\subsection{Tokenization Process} \label{sec:tokenization}

Given an input $\mathbf{u}_i$, the tokenizer $T_i$ transforms it into a token sequence $\mathbf{t}_{i}$ via the following three steps. First, a deep neural network (DNN)-based encoder, $E_{i}(\cdot)$, extracts the semantic information from the input, producing a sequence of $N$ continuous feature vectors, $\mathbf{Z}_{i} \in \mathbb{R}^{N \times d}$, where $d$ is the latent embedding dimension:
\begin{equation}
    \mathbf{Z}_{i} = E_{i}(\mathbf{u}_i; \theta_{i}^{E}),
\end{equation}
where $\theta_{i}^{E}$ denotes the set of parameters of the encoder, and $\mathbf{Z}_{i} = \{\mathbf{z}_{1}^{i}, \mathbf{z}_{2}^{i}, \dots, \mathbf{z}_{N}^{i}\}$ with each continuous feature vector $\mathbf{z}_{n}^{i} \in \mathbb{R}^{d}$.

Next, the tokenizer quantizes the feature sequence $\mathbf{Z}_{i}$. For each feature vector $\mathbf{z}_{n}^{i}$, it identifies the index of the nearest codeword in the pretrained codebook, $\mathcal{C}_{i} = \{\mathbf{c}_{1}^{i}, \mathbf{c}_{2}^{i}, \dots, \mathbf{c}_{K}^{i}\}$ where each codeword $\mathbf{c}_{j}^{i} \in \mathbb{R}^{d}$, which is stored in the knowledge base $\mathcal{K}_i$. The codebook consists of $K$ representative vectors. The quantization process is formulated as:
\begin{equation}\label{eq:Quantization}
    k_n = \underset{j \in \{1, \dots, K\}}{\arg\min} \left\| \mathbf{z}_{n}^{i} - \mathbf{c}_{j}^{i} \right\|_2^2, \quad \text{for } n=1, \dots, N.
\end{equation}
This step yields a sequence of discrete indices, $\mathbf{k}_i = \{k_1, k_2, \dots, k_N\}$, which is a compact representation of the input.

Finally, the tokenizer converts each index $k_n$ into a specific token set from the LLM's vocabulary, $\mathcal{V}$. This is achieved by a mapping function, $\text{map}(\cdot)$, which uses the semantic dictionary, $\mathcal{M}_i$. This dictionary, the second component of the knowledge base $\mathcal{K}_i$, stores the pre-established mapping from codebook indices to vocabulary tokens. We denote this lookup operation as:
\begin{equation}\label{eq:Mapping}
     \mathbf{v_n} = \text{map}_{i}(k_n; \mathcal{M}_{i}).
\end{equation}
Here, $\text{map}(k_n; \mathcal{M}_{i})$ represents the operation of looking up the key $k_n$ in the dictionary $\mathcal{M}_{i}$ to retrieve the corresponding value (the vocabulary token set $\mathbf{v_n}$). This results in the final sequence of LLM vocabulary tokens, $\mathbf{t}_i = \{\mathbf{v_1}, \mathbf{v_2}, \dots, \mathbf{v_N}\}$, as the output of the tokenizer. We distinguish between the sequence position $n$, the codebook index $k_n \in \{1, \dots, K\}$, and the vocabulary item $v_n \in \mathcal{V}$.

The detokenization process, carried out by a detokenizer $T_{i}^{-1}(\cdot)$, reverses the aforementioned tokenization steps. For a given sequence of tokens, the inverse mapper $\text{map}^{-1}(\cdot)$ is first applied 
to retrieve the corresponding sequence of codewords from the codebook $\mathcal{C}_i$. These codewords are then fed into a DNN-based decoder, $D_{i}(\cdot; \theta_{i}^{D})$, with trainable parameter set $\theta_{i}^{D}$, to reconstruct the original data. This decoder is an essential component for consructing $\mathcal{C}_{i}$ for $i \in \{s, c\}$, as described in the following subsection. However, in our final communication framework, only $D_s$ is used at the receiver during deployment.

\subsection{Construction of Knowledge Bases}
\label{sec:KB_construction}

\begin{figure*}[t]  
    \centering
    \includegraphics[width=0.85\linewidth]{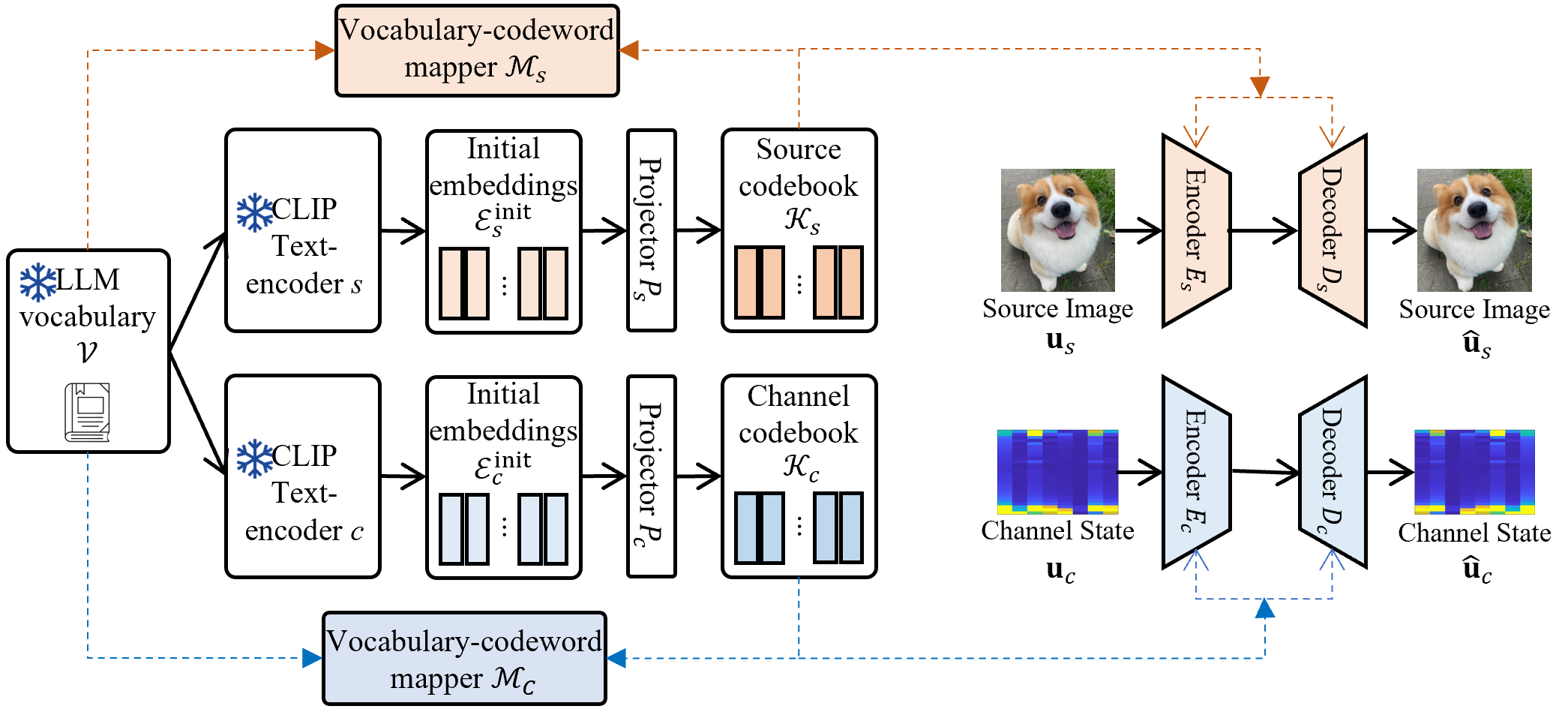}
    \caption{Construction of the source and channel knowledge bases.}
    \label{fig:construct}
\end{figure*}

The knowledge base, $\mathcal{K}_i$, is the cornerstone of our tokenization process. It is constructed offline for each $i \in \{s, c\}$ and formally defined as a pair comprising a codebook and a semantic dictionary, i.e., $\mathcal{K}_i = (\mathcal{C}_i, \mathcal{M}_i)$. The construction follows a two-stage process, consisting of codebook construction and dictionary construction.

\subsubsection{Codebook Construction}
To establish a discrete semantic codebook that operates within the LLM’s native token space, we design a specialized codebook construction framework.

\textit{Step 1. Vocabulary-informed initialization.} The core idea is to initialize the codebook $\mathcal{C}_{i}$ based on the LLM's vocabulary, $\mathcal{V}$. To achieve this, we adopt a projection-based approach. Specifically, as illustrated in Figure~\ref{fig:construct}, a pretrained and frozen CLIP model \cite{radford2021learning} is used to project the textual embeddings of the frozen vocabulary tokens $\mathcal{V}$ into an initial embedding set, denoted as $\mathcal{E}_{i}^{\text{init}} \in \mathbb{R}^{|\mathcal{V}| \times d_{\text{CLIP}}}$, where $d_{\text{CLIP}}$ denotes the dimensionality of the shared CLIP embedding space:
\begin{equation}
    \mathcal{E}_{i}^{\text{init}} = \text{CLIP}_{i}(\mathcal{V}).
\end{equation}

To make the projection results trainable and align them with the feature space of the VQ-VAE, we employ a stack of linear layers, denoted as $P_{i}(\cdot ; \theta_i^P) : \mathbb{R}^{d_{\text{CLIP}}} \to \mathbb{R}^{d}$, to further project $\mathcal{E}_{i}^{\text{init}}$ into the VQ-VAE latent space. This yields the foundational codebook $\mathcal{C}_{i}^{F} \in \mathbb{R}^{|\mathcal{V}| \times d}$, in which each codeword corresponds to a specific vocabulary token:
\begin{equation}
    \mathcal{C}_{i}^{F} = P_{i}(\mathcal{E}_{i}^{\text{init}}; \theta_i^P).
\end{equation}

To enable $\mathcal{C}_{i}$ to capture higher-level global semantics and prevent it from overfitting to low-level local details, we optionally perform a vocabulary extension to develop an extended codebook $\mathcal{C}_{i}^{E} \in \mathbb{R}^{|\mathcal{V}^{\text{ex}}| \times d}$. Specifically, we construct bigrams and trigrams by combining two or three lexical items from $\mathcal{V}$, forming an extended set $\mathcal{V}^{\text{ex}}$. Irrelevant or meaningless items in $\mathcal{V}^{\text{ex}}$ are then filtered out using a data-drive selection approach \cite{zhu2024beyond}. Let $\mathcal{U}_{i}$ denote the training dataset for $\mathbf{u}_{i}$. We compute the CLIP similarity between each sample in $\mathcal{U}_{i}$ and every lexical item in $\mathcal{V}^{\text{ex}}$, and retain the top-$\eta$ most relevant items, where $\eta$ is a tunable hyperparameter. In this case, the initialization process is conducted based on $\mathcal{V}^{\text{ex}}$ rather than the original $\mathcal{V}$. Since the extended codebook is designed for high-level semantic understanding, its projection does not need to align with the visual space.
\begin{equation}
    \mathcal{C}_{i}^{E} = \text{CLIP}_{i}(\mathcal{V}^{\text{ex}}).
\end{equation}

\textit{Step 2. Joint training.} We adopt the standard VQ-VAE training strategy to jointly optimize the projector $\theta_i^P$ together with the encoder and decoder parameters, $\theta_{i}^{E}$ and $\theta_{i}^{D}$, respectively. The overall objective function is given by:
\begin{equation} \label{eq:VQLoss}
    \mathcal{L}_{\text{VQ-VAE}} = \mathcal{L}_{\text{rec}} + \mathcal{L}_{\text{codebook}} + \beta \mathcal{L}_{\text{commit}}.
\end{equation}
The loss function in ~\eqref{eq:VQLoss} consists of three components.
 The first term, $\mathcal{L}_{\text{rec}}$, represents the reconstruction loss, which quantifies the discrepancy between the original input and its reconstructed counterpart. It is typically implemented as the mean squared error (MSE):
\begin{equation}
    \begin{split}
        \mathcal{L}_{\text{rec}} & = \| \mathbf{u}_i - \hat{\mathbf{u}}_i \|_2^2 \\
        &= \| \mathbf{u}_i - D_{i}(\{\mathbf{c}_{k_n}^i\}_{n=1}^N; \theta_{i}^{D}) \|_2^2.
    \end{split} 
\end{equation}
The remaining two terms are designed to address the challenges associated with quantizer training. The codebook loss, $\mathcal{L}_{\text{codebook}}$, encourages the codewords in $\mathcal{K}_{i}$, denoted as $\{\mathbf{c}_{k_n}^i\}_{n=1}^N$, to align with the encoder outputs by minimizing their $\ell_2$ distance:
\begin{equation}
    \mathcal{L}_{\text{codebook}} = \| \text{sg}[E_{i}(\mathbf{u}_i; \theta_{i}^{E})] - \{\mathbf{c}_{k_n}^i\}_{n=1}^N \|_2^2.
\end{equation} 
Here, $\text{sg}[\cdot]$ denotes the stop-gradient operator, which treats its argument as a constant to ensure that this loss updates only the codewords $\mathbf{c}_k^i$. Conversely, the commitment loss, $\mathcal{L}_{\text{commit}}$, encourages the encoder outputs to remain “committed" to the selected codebook vectors, thereby preventing excessive fluctuations:
\begin{equation}
    \mathcal{L}_{\text{commit}} = \| E_{i}(\mathbf{u}_i; \theta_{i}^{E}) - \text{sg}[\{\mathbf{c}_{k_n}^i\}_{n=1}^N] \|_2^2.
\end{equation}
The hyperparameter $\beta$ controls the relative importance of the commitment term. To enable backpropagation through the non-differentiable quantization step (i.e., the $\arg\min$ operation in~\eqref{eq:Quantization}), we adopt the straight-through estimator (STE), which directly copies the gradients from the input of the decoder $D_{i}(\cdot; \theta_{i}^{D})$  to the output of the encoder $E_{i}(\cdot; \theta_{i}^{E})$. 

Note that ~\eqref{eq:VQLoss} is extendable. For instance, to further enhance the performance of image-related tasks, the loss function can be augmented as follows:
\begin{equation}
    \mathcal{L}_{\text{VQ-VAE}}^{'} = \mathcal{L}_{\text{VQ-VAE}} + \lambda_1  \mathcal{L}_{\text{Percep}} + \lambda_2  \mathcal{L}_{\text{GAN}},
\end{equation} where $\mathcal{L}_{\text{Percep}}$ denotes a perceptual loss designed to enhance the realism of the reconstructed output \cite{esser2021taming}, while $\mathcal{L}_{\text{GAN}}$ represents an adversarial loss that encourages the authenticity of $\hat{\mathbf{u}}_i$. The coefficients  $\lambda_1$ and  $\lambda_2$ are used to weight these loss terms, respectively.

\subsubsection{Semantic Dictionary Construction}

The second component of the knowledge base, the semantic dictionary $\mathcal{M}_{i}$, is not learned but is established by design during the initialization phase. It captures the direct correspondence between the codebook indices and the items in the LLM vocabulary $\mathcal{V}$. 

Formally, the $\mathcal{M}_{i}$ is a static key-value data structure that maps each codebook index $k$ to its corresponding vocabulary token set $\mathbf{v_k}$:
\begin{equation}
    \mathcal{M}_{i} := \{ k \to \mathbf{v_k} \mid k \in \{1, \dots, K\}, \mathbf{v_k} \in \mathcal{V} \}.
\end{equation}
The initialization process ensures that the codeword is semantically rooted in the LLM vocabulary. 
While the VQ-VAE training fine-tunes the numerical values of the vectors in $\mathcal{C}_i$ (by updating $\theta_i^P$), this fundamental association recorded in the dictionary remains fixed. The mapping function $\text{map}_{i}(\cdot; \mathcal{M}_{i})$ introduced in~\eqref{eq:Mapping} is therefore implemented as a simple and efficient dictionary lookup. Once training is complete, the final knowledge base $\mathcal{K}_i = (\mathcal{C}_i, \mathcal{M}_{i})$ is stored for use during online communication.

\section{Theoretical Analysis}
\label{sec:theoretical_analysis}

\subsection{Task-Agnostic Semantic Communication: Definition and Taxonomy}

To distinguish the proposed architecture from existing semantic communication systems, we categorize existing paradigms according to how they accommodate variations in downstream tasks. Let $\mathcal{T}$ denote the set of tasks that may be requested at the receiver.

\begin{itemize}
    \item \textbf{Task-Specific:} This paradigm targets a single predefined task, i.e., $|\mathcal{T}|=1$. The encoder and decoder are optimized end-to-end for a specific objective and generally require retraining when the target task changes.

    \item \textbf{Multi-Task:} This paradigm supports a predefined finite set of tasks, i.e., $|\mathcal{T}|=N$. Although part of the encoder may be shared, the system usually relies on task-specific heads, decoders, or task identifiers. Extending the supported task set generally requires joint training, coordinated parameter updates, or architectural modification.

    \item \textbf{Task-Adaptive:} This paradigm can accommodate unseen or evolving tasks through explicit adaptation, such as online fine-tuning, adapter loading, prompt tuning, model updates, or dynamic knowledge-base updates. Such adaptation introduces additional communication, computation, or storage overhead.

    \item \textbf{Task-Agnostic:} This paradigm does not bind the communication system to a predefined downstream objective. Instead, different tasks are specified at runtime through a unified instruction interface, while the same communication and reasoning architecture is reused without task-specific retraining or additional task-specific modules.
\end{itemize}

\begin{table*}[t]
\centering
\caption{Taxonomy of semantic communication paradigms.}
\label{tab:taxonomy}
\renewcommand{\arraystretch}{1.10}
\setlength{\tabcolsep}{2.5pt}
\footnotesize
\resizebox{\textwidth}{!}{%
\begin{tabular}{p{2.2cm} p{2.8cm} p{3.1cm} p{3.4cm} p{3.0cm} p{3.2cm} p{2.8cm}}
\hline
\textbf{Paradigm} &
\textbf{Task Space} &
\textbf{Semantic Representation} &
\textbf{Adaptation Strategy} &
\textbf{External Knowledge} &
\textbf{Reasoning Engine} &
\textbf{Task Instruction} \\
\hline

Task-Specific &
Single predefined task &
Specialized latent space &
Retraining for new tasks &
Task-specific priors &
Specialized DNN &
Implicit \\

Multi-Task &
Finite predefined tasks &
Joint semantic space &
Joint training or retraining for new tasks &
Shared task-level priors &
Multi-head/shared DNN &
Task ID \\

Task-Adaptive &
Expanding task set &
Domain-adaptive representation &
Fine-tuning, adapters, or model updates &
Dynamically updated priors &
Adaptive model &
Adaptation signals or task prompts \\

Task-Agnostic &
Open-ended task set &
Unified semantic representation &
No task-specific retraining &
Shared semantic knowledge &
General-purpose frozen reasoning engine &
Runtime natural-language instruction \\
\hline
\end{tabular}%
}
\end{table*}

Table~\ref{tab:taxonomy} summarizes the distinctions among these paradigms in terms of task space, semantic representation, adaptation strategy, external knowledge, reasoning engine, and task instruction.

In the proposed framework, task-agnostic operation is realized through an offline-deployed semantic knowledge base. Specifically, the source and channel knowledge bases establish fixed mappings from non-linguistic observations to a unified token space before deployment. During online operation, the same tokenization modules, communication architecture, and frozen LLM are reused across downstream tasks. Task switching is achieved solely by changing the runtime natural-language instruction, rather than by retraining the encoder or decoder, fine-tuning the LLM, or introducing task-specific prediction heads.

The offline knowledge-base deployment should be distinguished from online task adaptation. Knowledge-base construction determines the modality coverage and semantic scope of a particular system deployment, whereas runtime instructions determine which downstream objective is executed within that scope. In this work, we focus on image-based semantic communication, and the source knowledge base is therefore constructed using a vision-language model. Consequently, the supported downstream tasks are vision-oriented. Extending the system to a previously unsupported modality, such as audio or video, may require the offline construction or adaptation of modality-specific knowledge-base and tokenization components. This constitutes a system-level extension rather than task-specific adaptation during online execution. Once the extended system is deployed, the communication architecture and the LLM remain frozen across downstream tasks.

\subsection{Semantic Alignment Analysis}

A key premise of the proposed framework is that the discrete tokens derived from non-linguistic data, such as image content and CSI, can be used by the LLM for downstream reasoning. However, the tokens in the native LLM vocabulary are originally associated with linguistic concepts, whereas image and CSI features are first transformed into discrete codebook indices through vector quantization. Therefore, the key question is not merely whether non-linguistic features can be converted into vocabulary tokens, but whether the resulting token representations preserve meaningful semantic relationships and remain relevant to downstream tasks.

To address this issue, the semantic alignment mechanism of the proposed framework is analyzed from three complementary perspectives: semantic proximity via cross-modal anchoring, feature preservation during quantization, and task relevance via in-context grounding.

\textbf{1) Semantic proximity via cross-modal anchoring.}
As described in Section 4.2.1, the foundational codebook is initialized using vocabulary embeddings extracted from a frozen CLIP text encoder. Since CLIP is trained through large-scale contrastive learning, semantically matched image-text pairs are encouraged to remain close in the shared embedding space while unrelated concepts are distributed apart. By anchoring the codebook to CLIP-grounded semantic embeddings, the proposed tokenization process inherits the semantic locality of the pretrained cross-modal representation space. Consequently, semantically similar visual or CSI features are more likely to be mapped to semantically related codewords and vocabulary tokens after tokenization.

This interpretation is further supported by recent language-quantized multimodal learning frameworks such as LQAE \cite{liu2023language}, which demonstrate that pretrained language codebooks can preserve semantic similarity patterns across modalities and support downstream reasoning with large language models.

\textbf{2) Feature preservation during quantization.}
The transition from continuous semantic features to discrete tokens is achieved through VQ-VAE-based vector quantization. Although quantization inevitably introduces information loss, the VQ-VAE training objective explicitly constrains the discrepancy between encoder outputs and their assigned codewords through reconstruction and commitment objectives. As a result, the learned codewords retain the dominant semantic characteristics of the underlying continuous feature representations.

Therefore, the quantization process preserves sufficient semantic structure from the original continuous feature space for subsequent LLM-based reasoning. Combined with the language-grounded codebook initialization, the quantized representations provide an approximate bridge between continuous non-linguistic features and discrete LLM-readable tokens.

\textbf{3) Task relevance via in-context grounding.}
Semantic proximity and quantization consistency alone do not guarantee
that the LLM can directly understand the physical meaning of CSI tokens
or the visual meaning of image tokens. In the proposed framework, task
relevance is established through pilot-assisted in-context grounding rather
than relying solely on the LLM's prior linguistic knowledge.

Given a task instruction $t_r$, channel tokens $\hat{t}_c$, in-context
demonstrations $\{(\hat{t}_{\mathrm{pilot}}^{(p)},t_{\mathrm{pilot}}^{(p)})\}_{p=1}^{P}$,
and query semantic tokens $\hat{t}_i$, the frozen LLM performs conditional inference as
\begin{equation}
\hat{y}
=
\arg \max_y
p_{\mathrm{LLM}}
\left(
y \mid
t_r,
\hat{t}_c,
\{(\hat{t}_{\mathrm{pilot}}^{(p)},t_{\mathrm{pilot}}^{(p)})\}_{p=1}^{P},
\hat{t}_i
\right).
\label{eq:task_relevance}
\end{equation}

The in-context demonstrations explicitly provide task-conditioned
correspondences between received semantic tokens and downstream
outputs, such as clean semantic tokens, class labels, or question-answer
pairs. The channel tokens provide a compact description of the current
transmission condition, while the pilot demonstrations provide empirical
examples describing how semantic distortions manifest under the current
channel realization.

Through self-attention over the prompt context, the frozen LLM can infer
task-conditioned correction or reasoning patterns and apply them to the
target query tokens. Importantly, the proposed framework does not assume
that the LLM can directly interpret an isolated CSI token or image token
from pre-training alone. Instead, the task relevance of these tokens is
established through contextual demonstrations.

This interpretation is consistent with recent studies on in-context learning
\cite{min2022rethinking}, which show that large language models can perform
downstream reasoning from structured demonstration patterns even when the
tokens themselves are not explicitly grounded in human-interpretable
semantics.

It is important to emphasize that the proposed analysis does not claim
perfect semantic preservation. The alignment quality still depends on
factors such as the quality of pretrained semantic embeddings, the codebook
resolution, the quantization distortion, and the reliability of received
tokens under noisy channels. Under severe channel degradation, semantic
distortion may weaken semantic proximity preservation and task grounding,
thereby degrading downstream reasoning performance.

\subsection{Computational Complexity}

The computational complexity of the proposed framework mainly originates from two components: semantic tokenization and LLM-based semantic reasoning.

\textbf{1) Complexity of Semantic Tokenization:}
Since the encoder architecture is fixed throughout this work,
the dominant computational cost of semantic tokenization
arises from vector quantization over the semantic codebook.
Let \(N\) denote the number of latent feature vectors extracted
by the encoder, \(K\) denote the codebook size, and \(d\)
denote the latent feature dimension. For each latent feature
vector, the tokenizer performs nearest-codeword retrieval over
the semantic codebook. Therefore, the resulting computational
complexity is approximately

\begin{equation}
\mathcal{O}(NKd).
\end{equation}

The subsequent mapping from codebook indices to LLM
vocabulary tokens is implemented through a pre-constructed
semantic dictionary and therefore incurs negligible additional
computational overhead.

\textbf{2) Complexity of LLM-Based Semantic Reasoning:}
The computational complexity of receiver-side semantic reasoning is determined by the autoregressive inference process of the frozen LLM. Let \(L_{\mathrm{in}}\) and \(L_{\mathrm{out}}\) denote the input prompt length and generated output length, respectively. The computational complexity of a decoder-only Transformer can be expressed as

\begin{equation}
\mathcal{O}\!\left(
N_{\mathrm{layer}}
\left[
(L_{\mathrm{in}}+L_{\mathrm{out}})^2 d_{\mathrm{LLM}}
+
(L_{\mathrm{in}}+L_{\mathrm{out}}) d_{\mathrm{LLM}}^2
\right]
\right),
\end{equation}
where \(N_{\mathrm{layer}}\) and \(d_{\mathrm{LLM}}\) denote the number of Transformer layers and the hidden embedding dimension of the frozen LLM, respectively. Since the LLM architecture remains fixed throughout deployment, both \(N_{\mathrm{layer}}\) and \(d_{\mathrm{LLM}}\) can be regarded as constants. Therefore, the inference complexity can be approximated as

\begin{equation}
\mathcal{O}\!\left(
(L_{\mathrm{in}}+L_{\mathrm{out}})^2
\right).
\end{equation}

The specific values of \(L_{\mathrm{in}}\) and \(L_{\mathrm{out}}\) depend on the structure of the downstream task. We next analyze the three representative tasks considered in this paper and derive their corresponding complexity scaling behaviors.

\subsubsection{Image Restoration}
For image restoration, each source image is represented by
\(M\) semantic tokens. To avoid constructing an excessively
long prompt, the receiver adopts window-based sequential
inference with a window size of \(m\). Each inference prompt
contains \(P\) reference windows and one query window.
Ignoring the fixed instruction and formatting tokens, the
effective input prompt length for one inference window is

\begin{equation}
L_{\mathrm{in}}^{\mathrm{rec}}
\approx
(P+1)m.
\end{equation}

Since each inference window generates approximately \(m\)
restored semantic tokens,

\begin{equation}
L_{\mathrm{out}}^{\mathrm{rec}}
\approx
m.
\end{equation}

Substituting these quantities into (25), the complexity of a
single inference window is

\begin{equation}
\mathcal{O}
\left(
(P+2)^2m^2
\right).
\end{equation}

Recovering a complete image requires approximately
\(N/m\) inference windows. Therefore, the overall complexity
of image restoration is

\begin{equation}
\mathcal{O}
\left(
\frac{M}{m}
(P+2)^2m^2
\right)
=
\mathcal{O}
\left(
M(P+2)^2m
\right).
\end{equation}

This result shows that the restoration complexity scales linearly with the source-token length \(M\) and the window size \(m\), while scaling quadratically with the number of in-context demonstrations \(P\). Therefore, increasing the context size generally improves the semantic reasoning capability of the frozen LLM but also incurs a higher computational cost.

\subsubsection{ Image Classification}
For an \(N\)-way \(K\)-shot classification task, the prompt
contains \(N_{\mathrm{way}}K_{\mathrm{shot}}\) support examples and one query image.
Let \(M\) denote the number of semantic tokens used to represent
one image, and let \(L_{\mathrm{lab}}\) denote the average label-token
length. The input prompt length can be approximated as

\begin{equation}
L_{\mathrm{in}}^{\mathrm{cls}}
\approx
N_{\mathrm{way}}K_{\mathrm{shot}}
(M+L_{\mathrm{lab}})
+M.
\end{equation}

Since the generated output typically consists of only one or a
few label tokens, the output length satisfies

\begin{equation}
L_{\mathrm{out}}^{\mathrm{cls}}
\ll
L_{\mathrm{in}}^{\mathrm{cls}}.
\end{equation}

Substituting these quantities into (25), the classification
complexity can be approximated as

\begin{equation}
\mathcal{O}
\left(
\left(
L_{\mathrm{in}}^{\mathrm{cls}}
\right)^2
\right).
\end{equation}

Therefore, the classification complexity scales approximately
quadratically with the prompt length and is primarily determined
by the number of classes \(N_{\mathrm{way}}\), the number of support
samples per class \(K_{\mathrm{shot}}\), and the semantic-token length
\(M\) of each support image.

\subsubsection{ Visual Question Answering}
For visual question answering, the prompt consists of \(P\)
reference image-question-answer examples and one query
image-question pair. Let \(M\), \(L_q\) and \(L_a\) denote
the image-token length, the average question-token length,
and the average answer-token length, respectively. Ignoring
fixed instruction and prompt-formatting tokens, the input
prompt length can be approximated as

\begin{equation}
L_{\mathrm{in}}^{\mathrm{vqa}}
\approx
P(M+L_q+L_a)
+M+L_q.
\end{equation}

Let \(L_{\mathrm{out}}^{\mathrm{vqa}}\) denote the number of tokens
generated for the target answer. Substituting these quantities
into (25), the VQA inference complexity is

\begin{equation}
\mathcal{O}
\left(
\left(
L_{\mathrm{in}}^{\mathrm{vqa}}
+
L_{\mathrm{out}}^{\mathrm{vqa}}
\right)^2
\right).
\end{equation}

Since the generated answer is usually much shorter than the
input prompt, i.e., \(L_{\mathrm{out}}^{\mathrm{vqa}} \ll
L_{\mathrm{in}}^{\mathrm{vqa}}\), the VQA complexity is mainly
determined by the number and length of the in-context
examples.

Overall, the receiver-side inference cost is task-dependent.
Image classification and visual question answering usually
require a single LLM inference call for each query, whereas
image restoration requires repeated window-based generation
over the complete semantic-token sequence. Therefore, under
the considered sliding-window implementation, image
restoration generally incurs higher inference cost than the
other two tasks. Nevertheless, all three tasks share the same
frozen LLM and communication architecture, and no
task-specific model retraining or parameter updating is
required.

\section{Case Studies and Performance Evaluation}
\label{sec:cspe}
In this section, we evaluate the versatility and robustness of our proposed framework. We demonstrate the task-agnostic nature of the framework by presenting case studies across three representative downstream tasks, including corrupted image restoration, image classification, and visual question answering. We begin by detailing the experimental setup, including the wireless channel configuration and the implementation details of the knowledge-driven modules. Subsequently, we present specific case studies for each task, specifying the constructed prompt $\mathbf{p}$ as defined in~\eqref{eq:prompt} and analyzing the resulting performance.

\subsection{Experimental Setup}
\label{sec:exp_setup}

To ensure the rigorous reproducibility of the proposed framework and to clarify the experimental configurations, we consolidate the key system parameters in Table~\ref{tab:parameters}. This includes the hyperparameters governing the offline knowledge base construction (e.g., codebook dimensions and loss weighting coefficients) as well as the variables dictating the online in-context decoding process (e.g., sliding window limits and semantic pilot allocations).

\begin{table*}[!t]
\centering
\footnotesize
\caption{Key System Parameters, Dimensions, and Hyperparameters. Entries in brackets are representative values; task-specific settings are given in the text.}
\label{tab:parameters}
\setlength{\tabcolsep}{6pt}
\renewcommand{\arraystretch}{1.05}
\begin{tabular*}{\textwidth}{@{\extracolsep{\fill}} c p{8.2cm} c}
\toprule
\textbf{Symbol} & \textbf{Parameter Description} & \textbf{Value / Domain} \\
\midrule
\multicolumn{3}{c}{\textit{System Dimensions \& Vector Spaces (Sections 3 \& 4)}} \\
\midrule
$|\mathcal{V}|$ & LLM vocabulary size (LLaMA-2-7B) & 32,000 \\
$d_{\text{CLIP}}$ & Native embedding dimension of the CLIP text encoder & 768 \\
$d$ & Latent embedding dimension of the VQ-VAE framework & 768 \\
$D_s, D_c$ & Dimensionality of the raw source signal and CSI & Task-specific \\
$N_s, N_c$ & Sequence lengths of the discrete source and channel tokens & Task-specific \\
\midrule
\multicolumn{3}{c}{\textit{Knowledge Base \& Tokenization (Section 4)}} \\
\midrule
$K$ & Size of the discrete semantic codebooks ($\mathcal{C}_s, \mathcal{C}_c$) & [e.g., 8192] \\
$\eta$ & Vocabulary subset size ($|\mathcal{V}^{\text{ex}}|$) for extended initialization & [e.g., 1000] \\
$\beta$ & Commitment loss weighting coefficient ($\mathcal{L}_{\text{commit}}$) & [e.g., 0.25] \\
$\lambda_1$ & Perceptual loss weighting coefficient ($\mathcal{L}_{\text{Percep}}$) & [e.g., 1.0] \\
$\lambda_2$ & Adversarial GAN loss weighting coefficient ($\mathcal{L}_{\text{GAN}}$) & [e.g., 0.5] \\
\midrule
\multicolumn{3}{c}{\textit{In-Context Decoding \& Tasks (Section 5)}} \\
\midrule
$M$ & Total token length of a single target image ($M = N_s$) & 256 \\
$P$ & Number of semantic pilots (reference images) & 10 \\
$m$ & Sliding window size for localized prompt construction & 4 \\
$N$ & Number of classes for $N$-way image classification & $\{2, 5\}$ \\
$K_{shot}$ & Number of support samples per class ($K$-shot) & $\{1, 3\}$ \\
$V$ & Number of distinct visual question types for VQA & 3 \\
\bottomrule
\end{tabular*}
\end{table*}

We consider an end-to-end multiple-input multiple-output communication scenario. The transmitter is equipped with a single-panel, dual-polarized $2\times2$ uniform planar array, resulting in a total of 8 transmit antenna ports. The receiver employs a single-panel, single-polarized $2\times1$ antenna array with 2 receive antenna ports. 

\begin{table}[t]
\centering
\caption{Channel Settings}
\label{tab:csi_categories}
\begin{tabular}{c c c}
\hline
\textbf{Category} & \textbf{Speed (km/h)} & \textbf{Delay Spread (ns)} \\
\hline
1 & 3   & 100 \\
2 & 300 & 300 \\
3 & 200 & 200 \\
4 & 200 & 50  \\
5 & 3   & 150 \\
6 & 100 & 250 \\
7 & 50  & 75  \\
8 & 100 & 175 \\
9 & 200 & 275 \\
10 & 100 & 25  \\
\hline
\end{tabular}
\end{table}

For the wireless channel, we follow the 3GPP TR 38.901 specification \cite{zhu20213gpp}, using the clustered delay line model with additive white Gaussian noise. To ensure reliable evaluation across varying channel conditions, we simulate 10 distinct channel profiles, whose specific parameter settings are summarized in Table~\ref{tab:csi_categories}. The entire physical-layer simulation, including the transmitter, receiver, and channel propagation, is implemented using Sionna~\cite{hoydis2022sionna}, an open-source library for link-level simulations.

For the core reasoning engine, we employ the pre-trained LLaMA-2 model~\cite{touvron2023llama} with 7 billion parameters (LLaMA-2-7B), which has a vocabulary of 32,000 tokens. The LLM remains frozen throughout all experiments.

Regarding the KB construction described in Section~\ref{sec:KB_construction}, we use the CLIP model with a ViT-L/14 backbone~\cite{radford2021learning}. Specifically:
\begin{itemize}
    \item For the source KB ($\mathcal{K}_s$), we use the standard pre-trained CLIP weights. The source tokenizer and detokenizer pair, $\{T_{s}, T_{s}^{-1}\}$, are trained using the ImageNet-1K dataset.
    \item For the channel KB ($\mathcal{K}_c$), since standard CLIP is not aligned with channel semantics, we fine-tune the CLIP model using a pre-collected dataset of channel state information (CSI). The details of this fine-tuning process are provided in Appendix. The channel tokenizer and detokenizer pair, $\{T_{c}, T_{c}^{-1}\}$, is trained on this same channel state dataset.
\end{itemize}

\subsection{Baselines and Ablation Settings}

To separately evaluate the contributions of channel-state information and LLM-based semantic reasoning, we consider three configurations: \textbf{CSI-LLM}, \textbf{noCSI-LLM}, and \textbf{Codec-only}. Here, LLM processing refers to the post-processing of the received semantic tokens by the frozen LLM before semantic reconstruction.

The \textbf{CSI-LLM} configuration corresponds to the proposed channel-aware receiver. In this configuration, the task instruction, the corrupted source tokens, and the channel tokens derived from the estimated CSI are jointly incorporated into the prompt. The frozen LLM therefore performs semantic inference conditioned on both the received semantic content and the current channel state.

The \textbf{noCSI-LLM} configuration retains the same frozen-LLM processing pipeline but removes the channel tokens from the prompt. Consequently, the LLM performs semantic inference using only the task instruction and the corrupted source tokens, without explicit information about the channel condition. The comparison between CSI-LLM and noCSI-LLM isolates the performance gain provided by CSI-conditioned semantic reasoning.

The \textbf{Codec-only} configuration removes the LLM-based post-processing stage. The received semantic tokens are directly mapped to the reconstruction through the underlying vector-quantization-based semantic codec, without CSI-conditioned prompting or LLM reasoning. Comparing noCSI-LLM with Codec-only quantifies the contribution of LLM-based semantic reasoning in the absence of explicit CSI, whereas comparing CSI-LLM with Codec-only measures the overall gain achieved by jointly exploiting CSI and LLM-based semantic processing.

These configurations enable the effects of channel-state information and LLM-based semantic reasoning to be evaluated separately, while keeping the semantic tokenizer, physical transmission process, and reconstruction module unchanged.

\subsection{Semantic Pilot Protocol and Prompt Construction}

To enable downstream in-context reasoning without incurring excessive communication overhead, the proposed framework adopts a semantic pilot protocol that explicitly separates contextual information into offline-shared and online-transmitted components.

Specifically, all clean ground-truth contextual references (the source tokens of reference images, classification labels, and standardized question-answer pairs) are assumed to be pre-shared and locally stored at the receiver prior to communication. Therefore, these semantic references do not contribute to the online transmission overhead during inference. This design is conceptually analogous to the use of pre-shared codebooks or protocol priors in conventional communication systems.

During online transmission, only the semantic pilots (i.e., the channel-corrupted versions of the reference samples) are transmitted through the physical channel to characterize the current channel condition. In the general design, similar to conventional pilot symbols in wireless systems, these semantic pilots need not be transmitted for every target sample: they can be updated periodically according to the channel coherence interval, so that the receiver constructs the channel-aware prompt context once and reuses it to decode multiple subsequent target samples within the same coherence block. Under this amortized protocol, the pilot-related transmission cost is spread over an entire coherence interval, and the effective bandwidth and latency overhead per target sample decreases as the number of samples transmitted within the same coherence block increases.

In the experiments reported in the remainder of this section, however, the corrupted reference tokens are transmitted together with each target sample. This per-sample reference transmission provides a conservative upper bound on the pilot overhead: it does not exploit the coherence-interval amortization described above, and therefore does not overstate the spectral efficiency of the proposed design. A joint evaluation of pilot overhead, prompt length, bandwidth efficiency, and inference latency under the amortized protocol is left for future work.

\subsection{Corrupted Image Restoration} \label{sec:restoration_exp}
To evaluate the image restoration capability, we employ a pilot-assisted in-context learning strategy. We define a set of $P$ reference images, shared \textit{a priori} between the transmitter and receiver, and denote their corresponding clean token sequences as $\{\mathbf{t}_s^{(p)}\}_{p=1}^{P}$. In our implementation, $P=10$ reference examples are used to construct the in-context demonstrations. These examples are transmitted under different channel and noise conditions, with SNR values ranging from $10$ dB to $1$ dB.

During the transmission of a target image corresponding to $\mathbf{t}_s$, the transmitter sends the concatenated sequence of reference and target tokens, $\left( \{\mathbf{t}_s^{(p)}\}_{p=1}^{P}, \mathbf{t}_s \right)$, to the receiver. The receiver detects the channel state tokens $\hat{\mathbf{t}}_{c}$ and the sequence of corrupted source tokens $\left( \{\hat{\mathbf{t}}_s^{(p)}\}_{p=1}^{P}, \hat{\mathbf{t}}_s \right)$. The objective is to reconstruct the clean target tokens $\mathbf{t}_{s}$ by using the LLM's in-context reasoning capabilities. For the query target image, the SNR values are set from $0$ dB to $-9$ dB, corresponding to more challenging channel conditions than those used in the in-context demonstrations.

The receiver constructs a prompt that instructs the LLM to learn the mapping from corrupted tokens to clean tokens under the current channel condition $\hat{\mathbf{t}}_c$. This is achieved by using the pairs $(\hat{\mathbf{t}}_s^{(p)}, \mathbf{t}_s^{(p)})$ as in-context demonstrations. Specifically, each demonstration contains the received channel tokens, the corrupted image-token segment, and the corresponding clean image-token segment. The prompt template follows the form ``Input: under channel condition $\hat{\mathbf{t}}_c$ and given the received image $\hat{\mathbf{t}}_s$; Output: $\mathbf{t}_s$''. To handle long sequences, we adopt a sliding window approach with a window size of $m$. In the experiments, we set $m=4$, i.e., the LLM predicts four clean semantic tokens at each generation step. Let $\mathbf{t}[j:j+m]$ denote a subsequence of tokens from index $j$ to $j+m$, and let $M$ denote the total number of tokens corresponding to a single image. Each image is represented by $M=256$ semantic tokens. The complete prompt $\mathbf{p}$ consists of three parts: the task instruction, $P$ in-context examples, and a query. The in-context examples provide input-output demonstrations, where each example contains the received channel tokens, the corrupted image-token segment, and the corresponding clean token segment. The query has the same input format as the examples but does not include the ground-truth clean tokens. Instead, the output field of the query is left blank and completed by the LLM. The prompt is structured as follows:

\begin{quote}
\footnotesize
\textbf{Instruction:}Learning a new language and predict the next $m$ tokens following the examples.

\textbf{In-context examples (for $p=1,\dots,P$ and sliding windows $j$):}\\
\quad Input: under channel condition $\hat{\mathbf{t}}_c^{(p)}$ and given the received image $\hat{\mathbf{t}}_s^{(p)}[j:j+m]$ \\
\quad Output: $\mathbf{t}_s^{(p)}[j:j+m]$

\textbf{Query (for sliding windows $j$):}\\
\quad Input: under channel condition $\hat{\mathbf{t}}_c$ and given the received image $\hat{\mathbf{t}}_s[j:j+m]$ \\
\textbf{Output:} $\tilde{\mathbf{t}}_s[j:j+m]$.
\end{quote}

To further evaluate the contribution of CSI information, we also construct a noCSI-processed control setting. In this setting, the frozen LLM is still used for token-level restoration, but the CSI tokens are removed from both the in-context examples and the query prompt. Therefore, the LLM can only infer the mapping from corrupted image tokens to clean image tokens based on the token pairs provided in the examples, without explicit channel-state information. The prompt for the noCSI-processed setting is structured as follows:

\begin{quote}
\small
\textbf{Instruction:} Learning a new language and predict the next $m$ tokens following the examples.

\textbf{In-context examples} $p=1,\dots,P$ and sliding windows $j$): \\
\textbf{Input:} received image tokens $\hat{\mathbf{t}}_s^{(p)}[j:j+m]$ \\
\textbf{Output:} clean tokens $\mathbf{t}_s^{(p)}[j:j+m]$

\textbf{Query} $(\text{for sliding window } j)$: \\
\textbf{Input:} received image tokens $\hat{\mathbf{t}}_s[j:j+m]$ \\
\textbf{Output:} predicted clean tokens $\tilde{\mathbf{t}}_s[j:j+m]$.
\end{quote}

Compared with the CSI-processed setting, the noCSI-processed setting keeps the same LLM, the same in-context learning strategy, the same sliding-window size $m=4$, and the same semantic-token restoration procedure. The only difference is that the channel tokens $\hat{\mathbf{t}}_c$ are excluded from the prompt. This comparison allows us to isolate the performance gain brought by CSI-assisted prompting under channel-corrupted image restoration.

The LLM generates the completed output, which forms the reconstructed segment of the target image tokens. This process is repeated in a sliding window manner until the entire sequence is recovered, termed $\tilde{\mathbf{t}}_{s}$. At each step, the generated four clean tokens are placed at the corresponding positions of the reconstructed token sequence. The process continues until all $256$ semantic tokens are recovered. Subsequently, the LLM feeds $\tilde{\mathbf{t}}_{s}$ into the image detokenizer $\mathcal{T}_{s}$ for final image restoration, as illustrated in Section~\ref{sec:framework}.

\begin{figure*}[t]
    \centering
    \subfloat[LPIPS versus SNR.]{%
        \includegraphics[width=0.33\textwidth]{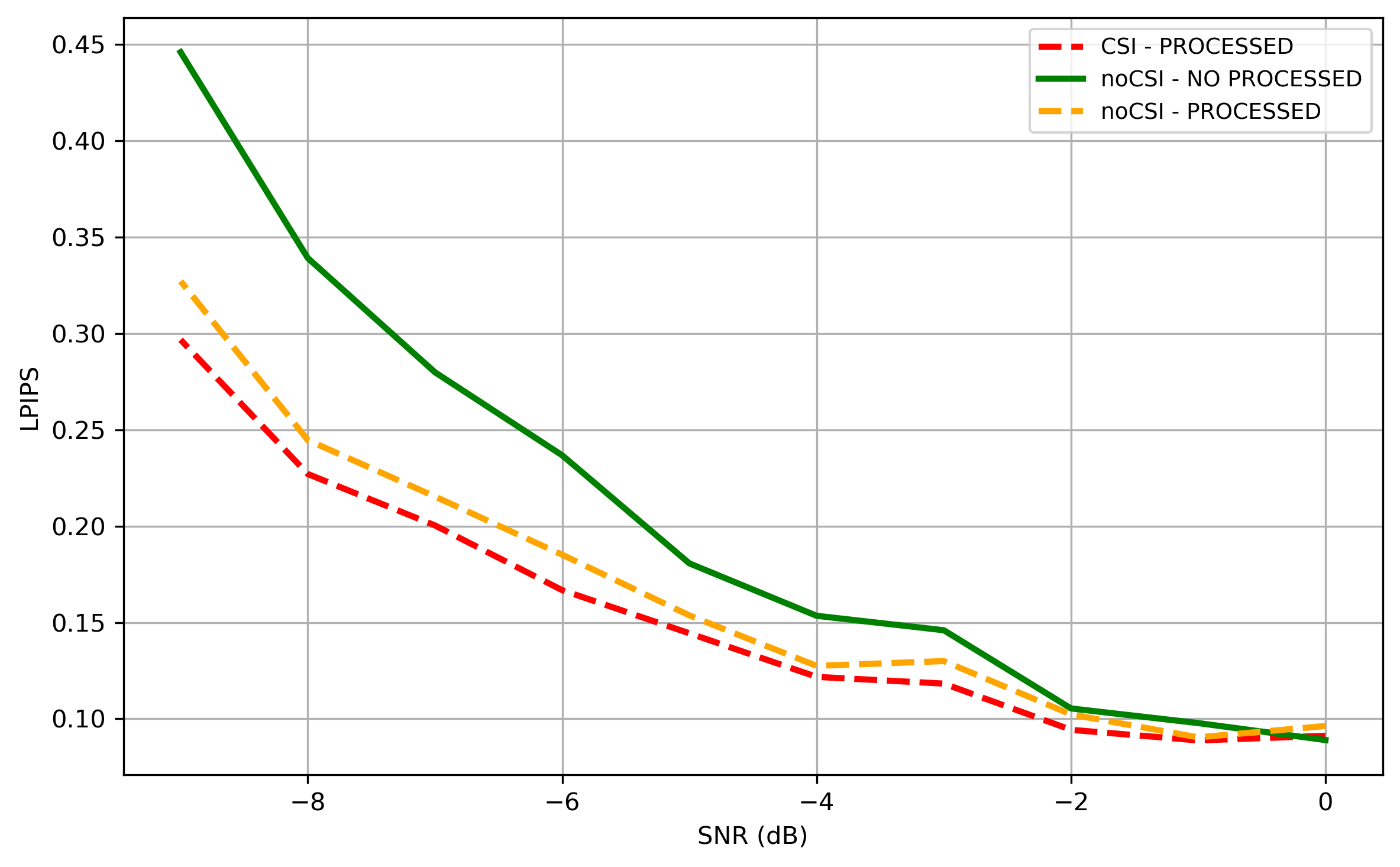}%
        \label{fig:csi_lpips}%
    }\hfill%
    \subfloat[PSNR versus SNR.]{%
        \includegraphics[width=0.33\textwidth]{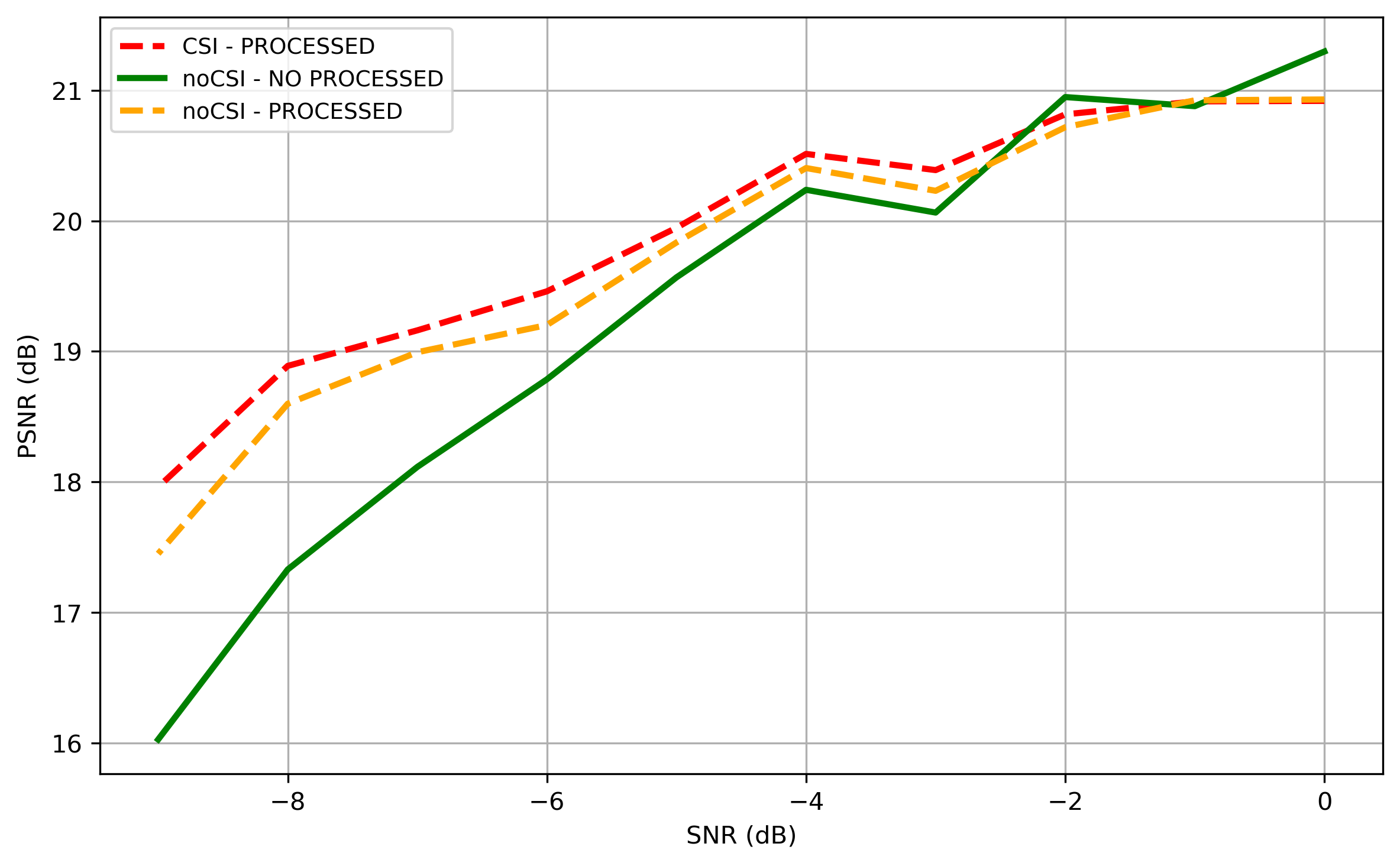}%
        \label{fig:csi_psnr}%
    }\hfill%
    \subfloat[SSIM versus SNR.]{%
        \includegraphics[width=0.33\textwidth]{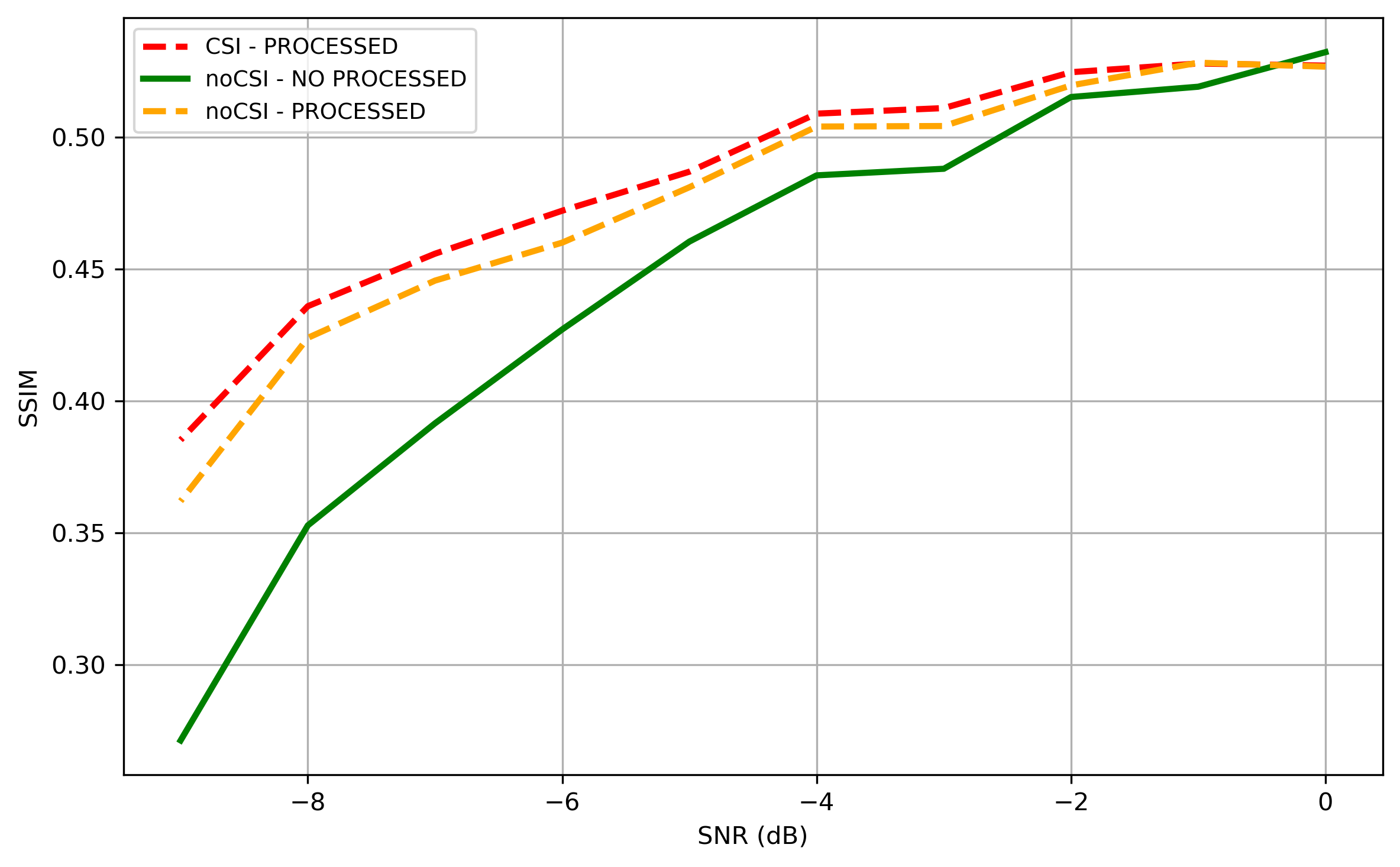}%
        \label{fig:csi_ssim}%
    }
\caption{
Image restoration performance under different channel-side information configurations.
The receiver is provided with $P=10$ in-context demonstrations consisting of paired noisy and clean token sequences of the same image under channel conditions ranging from $10$ dB to $1$ dB.
The LLM is then asked to recover the clean token sequence of a target noisy image.
CSI-Processed uses both CSI tokens and corrupted source tokens, noCSI-Processed uses only corrupted source tokens, and noCSI-NoProcessed performs direct decoding without LLM-based restoration.
(a) LPIPS versus SNR; (b) PSNR versus SNR; (c) SSIM versus SNR.
The results show that in-context restoration improves reconstruction quality compared with direct decoding, while CSI information provides additional gains in low-SNR regimes.
}
    \label{fig:csi_restoration}
\end{figure*}

Figure~\ref{fig:csi_restoration} compares the image restoration performance under three channel-side information configurations.
Several observations can be made from the results.

First, both CSI-Processed and noCSI-Processed outperform noCSI-NoProcessed in the low-SNR regime.
This indicates that the LLM can learn an effective corrupted-to-clean token mapping from the provided in-context demonstrations.
Compared with direct decoding, the processed schemes achieve lower LPIPS and higher PSNR/SSIM, demonstrating that in-context restoration can effectively compensate for channel-induced token distortions.

Second, CSI-Processed generally achieves the best performance among the three schemes, especially under severe channel conditions.
This suggests that CSI tokens provide useful side information for estimating the current channel distortion pattern.
By conditioning the restoration process on both corrupted source tokens and CSI tokens, the LLM can better infer the clean semantic token sequence.

Third, the performance gap between CSI-Processed and noCSI-Processed gradually decreases as the SNR increases.
At high SNRs, the channel introduces fewer token errors, and the in-context demonstrations alone already provide sufficient information for the LLM to infer the restoration mapping.
Therefore, the additional gain brought by explicit CSI becomes smaller in the high-SNR regime.

These results demonstrate that the proposed CSI-aware in-context restoration strategy is particularly beneficial under noisy channel conditions.
The CSI tokens act as an auxiliary condition that helps the LLM estimate the channel-dependent corruption pattern, while the noisy-clean token pairs provide task-specific examples for token-level restoration. 

This observation is consistent with the conditional restoration perspective, where the CSI-aware scheme estimates the clean token sequence based on both corrupted source tokens and channel-state tokens, i.e., $p(\mathbf{t}_s|\hat{\mathbf{t}}_s,\hat{\mathbf{t}}_c)$, rather than relying only on $p(\mathbf{t}_s|\hat{\mathbf{t}}_s)$.

\subsection{Image Classification}

To evaluate the image classification capacity, we conduct $N$-Way $K$-shot classification tasks. Similar to Section~\ref{sec:restoration_exp}, we employ a pilot-assisted in-context learning strategy. Given a set of $P$ reference images $\{\mathbf{t}_s^{(p)}\}_{p=1}^{P}$, we define their corresponding label tokens as $\{\mathbf{t}_{s, l}^{(p)}\}_{p=1}^{P}$, where $\mathbf{t}_{s, l}^{(p)} \in \mathcal{L}$ is the class label for reference image $p$, and $\mathcal{L} = \{L_{n}\}_{n=1}^{N}$ represents the label set for the $N$ classes.

To identify the class of a target image represented by $\mathbf{t}_s$, the transmitter sends the sequence $\left( \{\mathbf{t}_s^{(p)}\}_{p=1}^{N \times K}, \{\mathbf{t}_{s,l}^{(p)}\}_{p=1}^{N \times K}, \mathbf{t}_s \right)$. Here, $\{\mathbf{t}_s^{(p)}\}_{p=1}^{N \times K}$ and $\{\mathbf{t}_{s,l}^{(p)}\}_{p=1}^{N \times K}$ correspond to the tokens and labels of $N \times K$ randomly selected reference images (serving as the support set), respectively. $\mathbf{t}_s$ is the target image token. The receiver detects the channel state tokens $\hat{\mathbf{t}}_{c}$ and the sequence of corrupted source tokens and labels $\left( \{\hat{\mathbf{t}}_s^{(p)}\}_{p=1}^{N \times K}, \{\hat{\mathbf{t}}_{s, l}^{(p)}\}_{p=1}^{N \times K}, \hat{\mathbf{t}}_s \right)$. The objective is to identify the class of $\hat{\mathbf{t}}_{s}$, denoted as $\tilde{\mathbf{t}}_{s,l}$, by using the LLM's in-context reasoning capabilities.

The receiver constructs a prompt that instructs the LLM to learn the mapping from corrupted tokens to their original classes under the current channel condition $\hat{\mathbf{t}}_c$. This is achieved by using the pairs $(\hat{\mathbf{t}}_s^{(p)}, \mathbf{t}_{s, l}^{(p)})$ as in-context demonstrations. For the CSI-processed setting, each in-context example contains the received channel tokens, the corrupted image tokens, and the corresponding class label. The prompt is structured as follows:
The complete prompt $\mathbf{p}$ consists of three parts: the task instruction, $N\times K$ in-context examples, and a query. The in-context examples provide input-output demonstrations, where each example contains the received channel tokens, the corrupted image tokens, and the corresponding class label. The query follows the same input format as the examples but does not include the ground-truth class label. Instead, the output field of the query is left blank and completed by the LLM. The prompt is structured as follows:

\begin{quote}
\footnotesize
\textbf{Instruction:} For each pair of the channel condition input and received image input, the corresponding output is one of $\mathcal{L}=\{L_n\}_{n=1}^{N}$. 

\textbf{In-context examples} $(\text{for } p=1,\ldots,N\times K)$: \\ \textbf{Input:} under channel condition $\hat{\mathbf{t}}_c^{(p)}$ and given the received image $\hat{\mathbf{t}}_s^{(p)}$ \\ \textbf{Output:} class label $t_{s,l}^{(p)}$ 

\textbf{Query:}  

\textbf{Input:} under channel condition $\hat{\mathbf{t}}_c$ and given the received image $\hat{\mathbf{t}}_s$ \\ \textbf{Output:} predicted class label $\tilde{t}_{s,l}$. \end{quote} To further evaluate the contribution of CSI information, we also construct a noCSI-processed control setting. In this setting, the frozen LLM is still used for image classification, but the CSI tokens are removed from both the in-context examples and the query prompt. Thus, the LLM predicts the class label only from the corrupted image tokens and the in-context input-output pairs. The noCSI-processed prompt is structured as follows: \begin{quote} \small \textbf{Instruction:} For each of the following input-output pairs, the output is one of $\mathcal{L}=\{L_n\}_{n=1}^{N}$. 

\textbf{In-context examples} $(\text{for } p=1,\ldots,N\times K)$: \\ \textbf{Input:} received image tokens $\hat{\mathbf{t}}_s^{(p)}$ \\ \textbf{Output:} class label $t_{s,l}^{(p)}$ 

{\textbf{Query:}} \\ \textbf{Input:} received image tokens $\hat{\mathbf{t}}_s$ \\ \textbf{Output:} predicted class label $\tilde{t}_{s,l}$. \end{quote} Compared with the CSI-processed setting, the noCSI-processed setting uses the same frozen LLM, the same $N$-way $K$-shot in-context learning strategy, and the same corrupted image tokens. The only difference is that the received channel tokens $\hat{\mathbf{t}}_c$ are excluded from the prompt. This comparison allows us to quantify the benefit of CSI-assisted prompting for image classification under channel-corrupted token transmission. Subsequently, the LLM generates the identified class label, termed $\tilde{t}_{s,l}$, as described in Section III.

\begin{figure}[!b]
    \centering
    \includegraphics[width=0.98\linewidth]{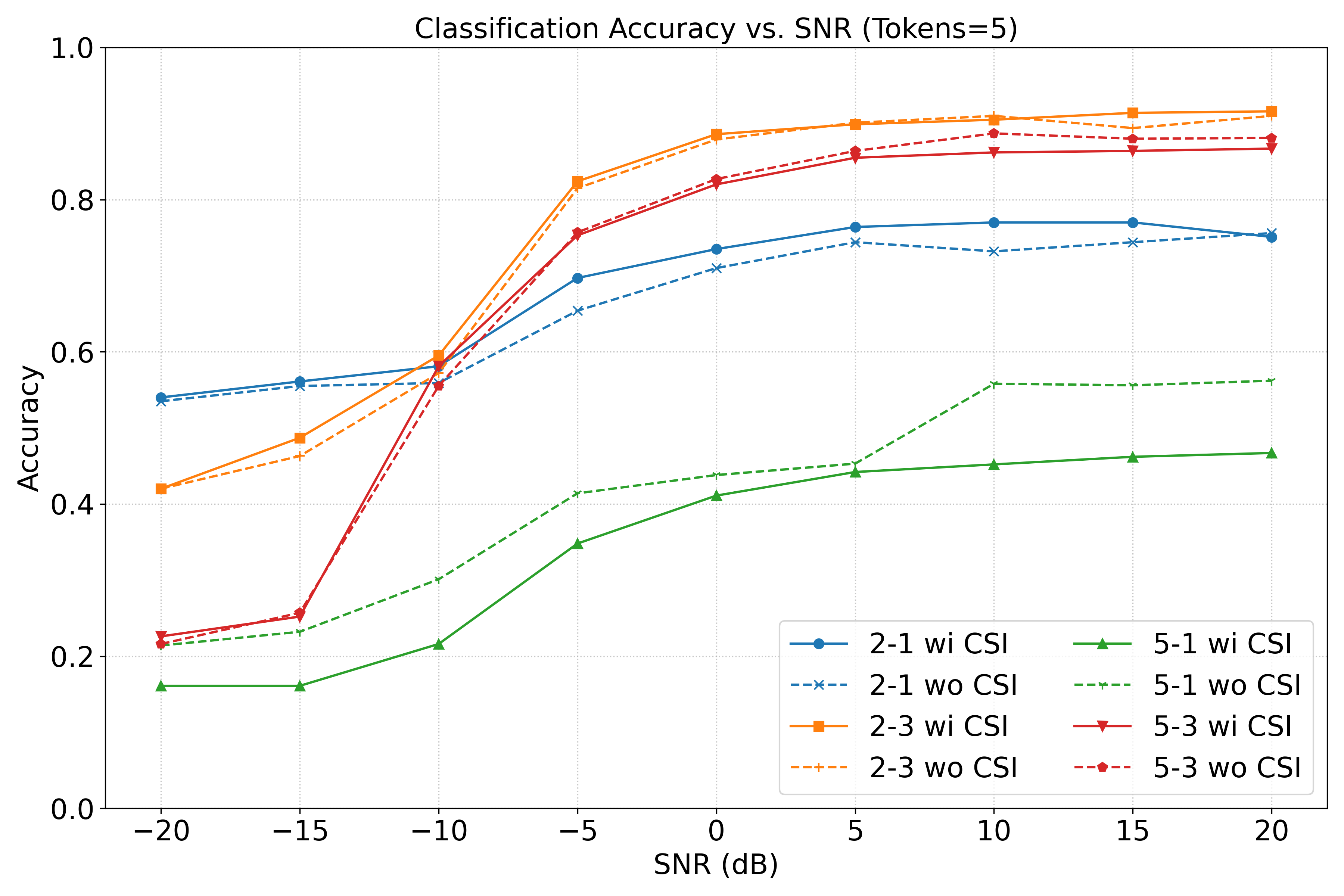}
    \caption{
    Classification accuracy under different SNRs for N-way K-shot image classification with Tokens=5.
    The receiver is provided with support examples and corresponding class labels as in-context demonstrations.
    Results are reported for 2-way 1-shot (2-1), 2-way 3-shot (2-3), 5-way 1-shot (5-1), and 5-way 3-shot (5-3) tasks.
    ``wi CSI'' denotes that channel-state information (CSI) tokens are included in the prompt, while ``wo CSI'' excludes CSI tokens.
    Increasing the number of support examples improves classification performance, whereas CSI provides additional gains mainly in low-SNR regimes.
    }
    \label{fig:fewshot_classification}
\end{figure}

Figure~\ref{fig:fewshot_classification} shows the classification accuracy under different SNRs for several N-way K-shot classification settings. Overall, the accuracy increases with SNR for all configurations, which indicates that higher channel quality helps preserve more reliable semantic tokens for downstream reasoning. The performance improvement is more evident in the low- and medium-SNR regions, where channel-induced token corruption is the main factor limiting classification accuracy. As the SNR further increases, the curves gradually become saturated, suggesting that the dominant bottleneck shifts from transmission distortion to the intrinsic difficulty of the few-shot classification task. The results also show that increasing the number of support examples improves performance. For both 2-way and 5-way classification, the 3-shot setting consistently achieves higher accuracy than the corresponding 1-shot setting, demonstrating that additional in-context demonstrations provide richer class-level evidence and help the LLM form a more reliable decision rule. In contrast, increasing the number of candidate classes makes the task more challenging. The 5-way tasks, especially the 5-way 1-shot case, show lower accuracy than the 2-way tasks because the LLM must distinguish among more classes with limited demonstrations and potentially corrupted semantic tokens. Another important observation is that the effect of CSI is task-dependent rather than uniformly positive. In the 2-way tasks, the curves with and without CSI are close, indicating that the received source tokens and support examples already provide sufficient information for classification. In the 5-way 1-shot setting, the CSI-assisted curve does not outperform the no-CSI counterpart, suggesting that the main limitation comes from insufficient class-discriminative evidence rather than the absence of explicit channel-state information. In this case, the support examples already implicitly reflect the current transmission condition through the association between noisy semantic tokens and their labels, while adding CSI tokens provides limited additional discriminative information. When more support examples are available, as in the 5-way 3-shot setting, the LLM obtains richer semantic evidence and the performance becomes more stable. These results indicate that CSI should be regarded as auxiliary channel context rather than universally beneficial information. For restoration-oriented tasks, CSI directly helps estimate token-level corruption patterns, whereas for classification-oriented tasks, its usefulness depends on the task difficulty, the number of available demonstrations, and whether channel information provides additional evidence beyond the support examples.

\subsection{Visual Question Answering} 

To evaluate the image understanding capabilities of the proposed framework, we conduct visual question answering (VQA) tasks, which also employs a pilot-assisted in-context learning strategy. We define a pool of $V$ distinct question types and provide their corresponding answers for each of the $P$ reference images. Consequently, the reference set is denoted as $\left \{\mathbf{t}_s^{(p)}, \{\mathbf{t}_{Q}^{(v)}, \mathbf{t}_{A}^{(p,v)}\}_{v=1}^{V} \right \}_{p=1}^{P}$, where $\mathbf{t}_{Q}^{(v)}$ represents the token sequence for the $v$-th question and $\mathbf{t}_{A}^{(p,v)}$ is the answer corresponding to the $p$-th reference image.

To execute a VQA instance involving a target image $\mathbf{t}_s$, we randomly select  one question index $v^* \in \{1, \dots, V\}$ as the target query. The transmitter constructs a token sequence consisting of $K$ randomly selected reference images (including their full set of $V-1$ question-answer pairs as context), followed by the tokens for the target image and the specific target question. The transmitted sequence is given by $\left( \left \{\mathbf{t}_s^{(p)}, \{\mathbf{t}_{Q}^{(v)}, \mathbf{t}_{A}^{(p,v)}\}_{v=1}^{V-1} \right \}_{p=1}^{K}, \mathbf{t}_s, \mathbf{t}_{Q}^{(v^*)} \right)$. The receiver detects the channel state tokens $\hat{\mathbf{t}}_{c}$ and the sequence of corrupted tokens, denoted as $\left( \left \{\hat{\mathbf{t}}_s^{(p)}, \{\hat{\mathbf{t}}_{Q}^{(v)}, \hat{\mathbf{t}}_{A}^{(p,v)}\}_{v=1}^{V-1} \right \}_{p=1}^{K}, \hat{\mathbf{t}}_s, \hat{\mathbf{t}}_{Q}^{(v^*)} \right)$. The objective is to generate the correct answer tokens $\tilde{\mathbf{t}}_{A}$ for the target image and query by using the LLM's in-context reasoning capabilities. Thus, the complete prompt $\mathbf{p}$ consists of three parts: the task instruction, the in-context examples, and a query. The in-context examples provide input-output demonstrations, where each example contains the received channel tokens, corrupted image tokens, question tokens, and the corresponding answer tokens. The query follows the same input format as the examples but does not include the ground-truth answer tokens. Instead, the answer field of the query is left blank and completed by the LLM. The prompt $\mathbf{p}$ is structured as follows:

\begin{quote}
\footnotesize
\textbf{Instruction:} You are a visual question answering system over a wireless channel. The channel condition is given by tokens, and the image/question tokens are affected by the channel.

\textbf{In-context examples (for $v=1,\dots,V-1$ and $p=1,\dots,K$):}\\
\quad Input: channel $\hat{\mathbf{t}}_c$, image tokens $\hat{\mathbf{t}}_s^{(p)}$, question tokens $\hat{\mathbf{t}}_{Q}^{(v)}$\\
\quad Output: answer tokens $\hat{\mathbf{t}}_{A}^{(p,v)}$

\textbf{Query:}\\
\quad Input: channel $\hat{\mathbf{t}}_c$, image tokens $\hat{\mathbf{t}}_s$, question tokens $\hat{\mathbf{t}}_{Q}^{(v^{*})}$\\
\textbf{Answer:} predicted answer tokens $\tilde{\mathbf{t}}_{A}$.
\end{quote}

\begin{figure*}[t]  
    \centering
    \includegraphics[width=1\linewidth]{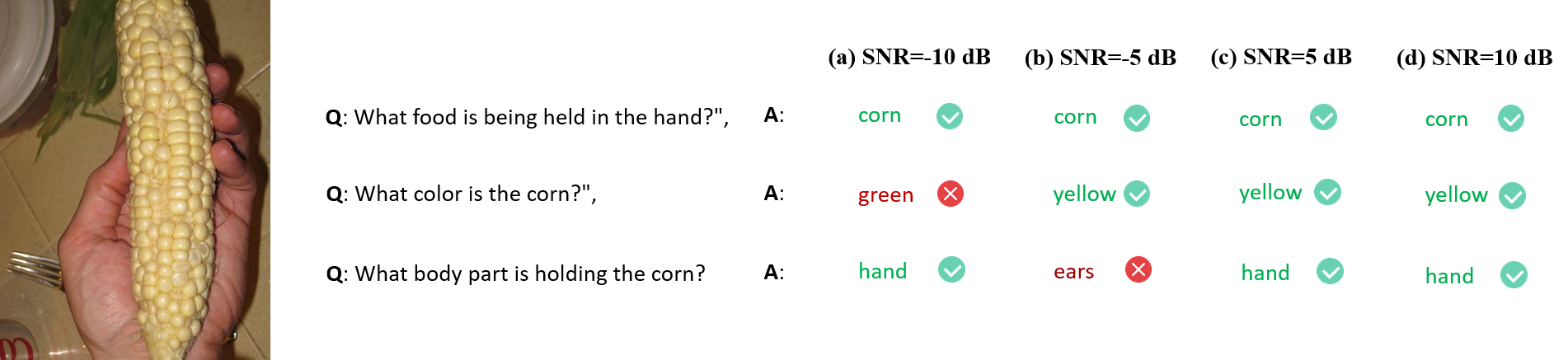}
    \caption{Results of visual question answering task under different SNRs.}
    \label{fig:VQA}
\end{figure*}

Figure \ref{fig:VQA} shows VQA results across varying SNR conditions, illustrating the impact of channel quality on semantic understanding and reasoning accuracy. In the high-SNR regime ($5$ to $10\,\mathrm{dB}$), the transmitted semantic tokens preserve the majority of critical information. This enables the LLM to accurately recognize the primary object and its attributes, identifying ``corn,'' ``yellow,'' and ``hand'' correctly. This demonstrates that reliable semantic transmission allows the LLM to perform effective visual grounding. Conversely, under low-SNR conditions ($-10\,\mathrm{dB}$ to $-5\,\mathrm{dB}$), severe channel noise corrupts the tokens, resulting in incomplete or misleading semantic representations. Consequently, the LLM generates erroneous or irrelevant responses (e.g., hallucinating ``green'' or misinterpreting features) that are inconsistent with the actual image content. This comparison indicates that SNR degradation compromises semantic integrity, propagating errors into the subsequent reasoning stages.

\subsection{Threats to Validity and Limitations}
\label{sec:threats_validity}

Despite the promising performance of the proposed framework, several limitations and potential threats to validity should be acknowledged.

First, regarding internal validity, the framework relies on several pretrained foundation models, including CLIP and LLaMA-2, whose learned representations inherently depend on their original training corpora. Consequently, biases or semantic priors embedded in these models may influence the tokenization and reasoning processes. In addition, implementation-specific design choices, such as prompt construction, codebook initialization, and quantization strategies, may also affect the observed performance. To reduce experimental inconsistencies, all simulations were conducted under standardized settings aligned with 3GPP TR 38.901 channel specifications and were repeatedly cross-validated across multiple channel realizations.

Second, concerning external validity, the current evaluation primarily focuses on image-oriented semantic tasks and standardized wireless channel models. Although the framework demonstrates robustness across several downstream tasks, its generalizability to real-world 6G environments, unseen semantic domains, and other modalities such as audio, video, or tactile semantics remains insufficiently explored. The current experiments mainly consider moderate-scale task settings, and further validation under large-scale multi-user and heterogeneous network scenarios is still required.

Third, from the perspective of construct validity, the present study mainly adopts SSIM, classification accuracy, and task success rate as evaluation metrics. While these metrics effectively reflect reconstruction fidelity and downstream task performance, they do not fully characterize semantic communication efficiency. In particular, semantic consistency, semantic preservation capability, transmission latency, bandwidth efficiency, and semantic distortion remain difficult to quantify in a unified manner. The absence of universally accepted semantic communication metrics therefore remains an open challenge for the broader research community.

In terms of scalability and practical deployment, the receiver-side dependence on a frozen large language model introduces non-negligible computational and memory overhead. Continuous in-context reasoning over long token sequences may lead to increased inference latency and energy consumption, especially in resource-constrained edge devices. Although the proposed framework avoids task-specific retraining, practical deployment may still require lightweight model compression, token pruning, knowledge base compression, and efficient inference acceleration techniques.

Finally, the use of generative LLMs introduces potential reliability concerns. Under severely corrupted channel conditions, the reasoning model may occasionally generate semantically plausible yet incorrect outputs due to hallucination effects induced by distorted semantic tokens. While such behavior is partially mitigated by the inclusion of channel-aware semantic prompts, reliability guarantees for safety-critical applications have not yet been fully established. Future work will investigate uncertainty-aware decoding, confidence estimation, and robust semantic verification mechanisms to improve trustworthiness in practical deployments.

\section{Conclusion}
In this paper, we investigated a knowledge-enhanced semantic communication framework that integrates source semantics, task semantics, and channel conditions into a unified knowledge base. By using vector quantization and large language models, the proposed approach enables structured semantic representation and task-aware inference, thereby overcoming the limitations of conventional task-specific semantic communication systems. Experimental results demonstrate that the proposed method achieves consistent performance gains across multiple semantic tasks, validating its effectiveness and robustness under varying channel conditions.

The proposed unified knowledge base also provides a flexible and extensible architecture that supports task-agnostic semantic reasoning without additional model retraining. This design not only improves communication efficiency but also offers a practical pathway toward universal semantic communication systems envisioned for future 6G networks. Future work will focus on theoretical analysis of semantic effectiveness, lightweight knowledge base construction, and large-scale system-level validation in more complex communication scenarios.

\appendices

\section{Details of Fine-Tuning CLIP}
\label{sec:appendix}

As discussed in Section~\ref{sec:exp_setup}, we fine-tune the original CLIP model~\cite{radford2021learning} to construct the channel knowledge base, $\mathcal{K}_{c}$, as the standard pre-trained weights are not aligned with wireless channel semantics. We construct a CSI dataset using the MATLAB 5G Toolbox, adhering to the parameter settings detailed in Section~\ref{sec:exp_setup}. 

Due to varying channel configurations, the raw CSI samples exhibit different dimensions. To standardize the input for the neural network, all samples are resized to a fixed spatial resolution of $32 \times 32$, with zero-padding applied where necessary. The complex-valued CSI data are decomposed into real and imaginary components and stacked to form two-channel 2 dimensional tensors, enabling image-like processing. Consequently, each CSI data point is reshaped into a tensor of size $2 \times 32 \times 32$ and paired with a textual description corresponding to its specific channel category.

Regarding the model architecture, we modify the initial patch embedding layer to accommodate the two-channel CSI inputs. With the exception of this input convolutional layer, the remainder of the CLIP architecture remains unchanged from the original implementation.

\section{Communication-Theoretic Interpretation of Channel-Aware Reasoning}
\label{subsec:comm_theoretic_channel_reasoning}

Following the receiver-side reasoning formulation in Eq.~(4), we further provide a communication-theoretic interpretation of how the received channel tokens $\hat{\mathbf{t}}_c$ assist the LLM-based receiver in recovering semantic information from channel-corrupted source tokens $\hat{\mathbf{t}}_s$. The key idea is to model wireless transmission as a channel-conditioned token perturbation process, where the physical channel state affects the token error distribution, and the received channel tokens provide side information for conditioning this distribution.

Let $\mathbf{t}_s=[t_{s,1},\ldots,t_{s,N_s}]$ denote the transmitted source-token sequence generated by the source tokenizer $T_s(\cdot)$ in Eq.~(1), and let $\hat{\mathbf{t}}_s=[\hat{t}_{s,1},\ldots,\hat{t}_{s,N_s}]$ denote the received source-token sequence after wireless transmission, demodulation, and decoding. In the considered physical-layer transmission, the source-token sequence is first converted into a binary stream $\mathbf{b}_s=\mathcal{B}(\mathbf{t}_s)$, where $\mathcal{B}(\cdot)$ denotes the token-to-bit mapping. The resulting bit stream is then transmitted through a physical-layer chain involving channel coding, modulation, resource-grid mapping, wireless propagation, soft demodulation, and decoding. Therefore, the token errors are not required to be independent across token positions. Instead, the physical channel state $\mathbf{h}$, together with the SNR $\gamma$ and the adopted physical-layer configuration $\mathcal{C}$, induces a sequence-level token perturbation distribution:
\begin{equation}
\Pi_{\mathbf{h},\gamma,\mathcal{C}}^{\mathrm{seq}}(\hat{\mathbf{t}}_s|\mathbf{t}_s)
=
P(\hat{\mathbf{t}}_s \mid \mathbf{t}_s,\mathbf{h},\gamma,\mathcal{C}),
\label{eq:token_transition_distribution}
\end{equation}
where $\mathcal{C}$ includes the modulation, coding, transport-block structure, and resource-grid mapping. Equivalently, this sequence-level token perturbation distribution can be related to the physical-layer bit-level transition as
\begin{equation}
P(\hat{\mathbf{t}}_s|\mathbf{t}_s,\mathbf{h},\gamma,\mathcal{C})
=
\sum_{\hat{\mathbf{b}}_s:\mathcal{B}^{-1}(\hat{\mathbf{b}}_s)=\hat{\mathbf{t}}_s}
P(\hat{\mathbf{b}}_s|\mathcal{B}(\mathbf{t}_s),\mathbf{h},\gamma,\mathcal{C}).
\label{eq:sequence_token_perturbation}
\end{equation}
This formulation explicitly establishes the relationship between the physical channel state $\mathbf{h}$ and the token error distribution of the received source-token sequence $\hat{\mathbf{t}}_s$, without requiring a token-wise independence assumption. Without channel-side information, estimating this sequence-level token perturbation distribution is generally ill-posed, since different physical channel states may induce different token error patterns.

In the proposed framework, the transmitter tokenizes the CSI into channel tokens according to Eq.~(2), which can be written in a more general form as
\begin{equation}
\mathbf{t}_c = T_c(\mathbf{h},\gamma,\mathcal{C},\mathcal{K}_c),
\label{eq:channel_tokenization_recalled}
\end{equation}
where $T_c(\cdot)$ denotes the channel tokenizer and $\mathcal{K}_c$ denotes the channel knowledge base. After transmission, the receiver obtains the potentially corrupted channel-token sequence $\hat{\mathbf{t}}_c$, which is included in the unified prompt $\mathbf{p}=[\mathbf{t}_r;\hat{\mathbf{t}}_c;\hat{\mathbf{t}}_s]$ in Eq.~(3). Thus, $\hat{\mathbf{t}}_c$ can be interpreted as an observable token-level surrogate of the underlying channel state. Conditioned on the received channel tokens, the token perturbation distribution can be written as
\begin{equation}
P(\hat{\mathbf{t}}_s|\mathbf{t}_s,\hat{\mathbf{t}}_c,\gamma,\mathcal{C})
=
\int
\Pi_{\mathbf{h},\gamma,\mathcal{C}}^{\mathrm{seq}}(\hat{\mathbf{t}}_s|\mathbf{t}_s)
P(\mathbf{h}|\hat{\mathbf{t}}_c)
\mathrm{d}\mathbf{h}.
\label{eq:csi_conditioned_token_perturbation}
\end{equation}
This expression shows that the channel tokens do not directly recover the semantic content. Instead, they provide channel-side information that helps the receiver condition its inference on the possible token error pattern under the current channel condition.

Eq.~\eqref{eq:csi_conditioned_token_perturbation} provides the communication-theoretic basis for the likelihood term used in the following MAP-style semantic recovery. Specifically, for image-related recovery tasks, a candidate output sequence $\mathbf{t}_{\mathrm{out}}$ can be viewed as a hypothesized clean semantic-token sequence corresponding to the transmitted source tokens $\mathbf{t}_s$. Therefore, the CSI-conditioned perturbation model in Eq.~\eqref{eq:csi_conditioned_token_perturbation} induces the likelihood of observing the corrupted source tokens $\hat{\mathbf{t}}_s$ under a candidate semantic output, denoted as $P_{\mathrm{seq}}(\hat{\mathbf{t}}_s|\mathbf{t}_{\mathrm{out}},\hat{\mathbf{t}}_c)$. For notational simplicity, the SNR $\gamma$ and the physical-layer configuration $\mathcal{C}$ are omitted in the following MAP derivation, since they are either fixed in the considered transmission setting or encoded into the received channel-token representation $\hat{\mathbf{t}}_c$.

Based on this channel-conditioned token perturbation model, the LLM-based receiver in Eq.~(4) can be interpreted as performing an approximate MAP-style semantic recovery process. Given the corrupted source tokens $\hat{\mathbf{t}}_s$, the received channel tokens $\hat{\mathbf{t}}_c$, and the task instruction $\mathbf{t}_r$, the receiver aims to infer the most probable semantic output:
\begin{equation}
\mathbf{t}_{\mathrm{out}}^{*}
=
\arg\max_{\mathbf{t}_{\mathrm{out}}}
P(\mathbf{t}_{\mathrm{out}}|\hat{\mathbf{t}}_s,\hat{\mathbf{t}}_c,\mathbf{t}_r).
\label{eq:posterior_semantic_recovery}
\end{equation}
Applying Bayes' theorem gives
\begin{equation}
P(\mathbf{t}_{\mathrm{out}}|\hat{\mathbf{t}}_s,\hat{\mathbf{t}}_c,\mathbf{t}_r)
\propto
P(\hat{\mathbf{t}}_s|\mathbf{t}_{\mathrm{out}},\hat{\mathbf{t}}_c,\mathbf{t}_r)
P(\mathbf{t}_{\mathrm{out}}|\hat{\mathbf{t}}_c,\mathbf{t}_r).
\label{eq:bayes_semantic_recovery}
\end{equation}
Under the assumption that the channel-induced token corruption is independent of the task instruction, once the candidate semantic output and the received channel tokens are given, we have
\begin{equation}
P(\hat{\mathbf{t}}_s|\mathbf{t}_{\mathrm{out}},\hat{\mathbf{t}}_c,\mathbf{t}_r)
\approx
P_{\mathrm{seq}}(\hat{\mathbf{t}}_s|\mathbf{t}_{\mathrm{out}},\hat{\mathbf{t}}_c),
\label{eq:likelihood_independence}
\end{equation}
where $P_{\mathrm{seq}}(\hat{\mathbf{t}}_s|\mathbf{t}_{\mathrm{out}},\hat{\mathbf{t}}_c)$ is the CSI-conditioned sequence-level likelihood induced by the token perturbation model in Eq.~\eqref{eq:csi_conditioned_token_perturbation}.
 The semantic prior of the output is mainly determined by the task instruction and the in-context demonstrations, and is assumed to be independent of the instantaneous channel condition, i.e.,
\begin{equation}
P(\mathbf{t}_{\mathrm{out}}|\hat{\mathbf{t}}_c,\mathbf{t}_r)
\approx
P(\mathbf{t}_{\mathrm{out}}|\mathbf{t}_r).
\label{eq:prior_independence}
\end{equation}
Therefore, the receiver-side inference can be approximated as
\begin{equation}
\mathbf{t}_{\mathrm{out}}^{*}
\approx
\arg\max_{\mathbf{t}_{\mathrm{out}}}
P_{\mathrm{seq}}(\hat{\mathbf{t}}_s|\mathbf{t}_{\mathrm{out}},\hat{\mathbf{t}}_c)
P(\mathbf{t}_{\mathrm{out}}|\mathbf{t}_r).
\label{eq:map_style_semantic_recovery}
\end{equation}

In Eq.~\eqref{eq:map_style_semantic_recovery}, the term $P(\mathbf{t}_{\mathrm{out}}|\mathbf{t}_r)$ represents the task-conditioned semantic prior provided by the task instruction and in-context demonstrations, while $P_{\mathrm{seq}}(\hat{\mathbf{t}}_s|\mathbf{t}_{\mathrm{out}},\hat{\mathbf{t}}_c)$ represents the channel-conditioned sequence-level likelihood of observing the corrupted source tokens under a candidate semantic output. Therefore, the received channel tokens $\hat{\mathbf{t}}_c$ help constrain the possible token error patterns induced by the wireless channel and guide the LLM-based receiver to balance semantic prior knowledge with channel-conditioned token perturbations.

It should be noted that this formulation does not claim that the frozen LLM explicitly computes a strictly optimal MAP decoder. Rather, it provides a communication-theoretic interpretation of the proposed channel-aware reasoning mechanism: the received channel tokens $\hat{\mathbf{t}}_c$ serve as channel-side information for conditioning the sequence-level token error distribution, and the LLM-based receiver approximates the resulting semantic recovery process through in-context reasoning.
 

\bibliographystyle{IEEEtran}
\bibliography{sample}

\end{document}